\documentclass{article}

\usepackage{microtype}
\usepackage{graphicx}
\usepackage{subcaption}
\usepackage{booktabs}
\usepackage{soul}
\usepackage{hyperref}

\usepackage[preprint]{icml2027}

\usepackage{amsmath}
\usepackage{amssymb}
\usepackage{mathtools}
\usepackage{amsthm}

\usepackage[capitalize,noabbrev]{cleveref}

\usepackage[T1]{fontenc}
\usepackage[utf8]{inputenc}
\usepackage{inconsolata}
\usepackage{xurl}

\usepackage{xspace}
\usepackage{array}
\usepackage{xcolor}
\usepackage{listings}
\lstdefinestyle{prompt}{basicstyle=\ttfamily\scriptsize,breaklines=true,breakatwhitespace=true,
  columns=fullflexible,keepspaces=true,upquote=true,showstringspaces=false,frame=single,rulecolor=\color{gray},
  framesep=3pt,xleftmargin=4pt,xrightmargin=4pt,aboveskip=6pt,belowskip=4pt,captionpos=t}
\crefname{lstlisting}{Listing}{Listings}
\Crefname{lstlisting}{Listing}{Listings}
\usepackage{newfloat}
\DeclareFloatingEnvironment[name=Prompt,listname={List of Prompts},fileext=lop,placement=htbp]{promptfloat}
\crefname{promptfloat}{Prompt}{Prompts}
\Crefname{promptfloat}{Prompt}{Prompts}
\usepackage[most]{tcolorbox}
\definecolor{PromptFill}{gray}{0.985}
\definecolor{PromptRule}{gray}{0.80}
\definecolor{PromptAccent}{HTML}{475569}
\definecolor{SkillAccent}{HTML}{0F766E}
\newtcbinputlisting{\promptfile}[4][PromptAccent]{%
  listing only, listing file={#4},
  listing options={style=prompt,frame=none,xleftmargin=0pt,xrightmargin=0pt,aboveskip=0pt,belowskip=0pt},
  enhanced, sharp corners,
  colback=PromptFill, colframe=PromptRule, boxrule=0.4pt,
  borderline west={2.2pt}{0pt}{#1},
  colbacktitle=#1!9!white, coltitle=#1!80!black,
  fonttitle=\sffamily\bfseries\footnotesize,
  title={#2\hfill{\mdseries\ttfamily\scriptsize #3}},
  toptitle=1.5pt, bottomtitle=1.5pt, titlerule=0.4pt,
  left=7pt, right=7pt, top=4pt, bottom=4pt, before skip=2pt, after skip=2pt}
\newtcbinputlisting{\promptfilebreakable}[4][PromptAccent]{%
  listing only, listing file={#4},
  listing options={style=prompt,frame=none,xleftmargin=0pt,xrightmargin=0pt,aboveskip=0pt,belowskip=0pt},
  enhanced, breakable, sharp corners,
  colback=PromptFill, colframe=PromptRule, boxrule=0.4pt,
  borderline west={2.2pt}{0pt}{#1},
  colbacktitle=#1!9!white, coltitle=#1!80!black,
  fonttitle=\sffamily\bfseries\footnotesize,
  title={#2\hfill{\mdseries\ttfamily\scriptsize #3}},
  toptitle=1.5pt, bottomtitle=1.5pt, titlerule=0.4pt,
  left=7pt, right=7pt, top=4pt, bottom=4pt, before skip=6pt, after skip=2pt}
\newcommand{\name}{\textcolor{brown}{\textsc{OpenTeam}}\xspace}

\icmltitlerunning{Scaling up the Agent Team Size while Scaling Down Model Parameters}

\begin{document}

\twocolumn[
  \icmltitle{Scaling Up While Scaling Down: Enabling Coordination for \\
  Teams of Smaller Open-Weight Agents}

  \begin{icmlauthorlist}
    \icmlauthor{Liaoyaqi Wang}{ut}
    \icmlauthor{Yang Shen}{jhu}
    \icmlauthor{Lihe Li}{ut}
    \icmlauthor{Joydeep Biswas}{ut}
    \icmlauthor{Peter Stone}{ut}
    \icmlauthor{Elias Stengel-Eskin}{ut}
  \end{icmlauthorlist}
    \begin{center}
    {Project page: \href{https://gincolab.github.io/OpenTeam}{\textcolor{blue}{\nolinkurl{https://gincolab.github.io/OpenTeam}}}}
  \end{center}
  \icmlaffiliation{ut}{The University of Texas at Austin, Austin, TX, USA}
  \icmlaffiliation{jhu}{Johns Hopkins University, Baltimore, MD, USA}

  \icmlcorrespondingauthor{Liaoyaqi Wang, Elias Stengel-Eskin}{lw33287@eid.utexas.edu}

  \icmlkeywords{Multi-Agent Systems, Language Model Agents, Long-Horizon Tasks, ICML}

  \vskip 0.3in
]

\printAffiliationsAndNotice{}

\begin{abstract}
Increasing the number of agents in a multi-agent team is a promising new axis for scaling, but most prior attempts have scaled only proprietary models, making
teams costly to run and hard to analyze due to hidden reasoning.
We instead ask how we can scale teams of smaller open-weight agents, and what kinds of
problems can be tackled by such teams.
To study these questions, we build \name, a harness for decentralized agent teams that works across model sizes and families. 
It first introduces two dimensions to scaling, running agents in parallel and sequentially replacing those that quit with fresh agents. It also manages each agent's context, and lets agents coordinate through messages and artifacts left in the shared repository.
These three contributions are critical: we evaluate on 8 tasks across 6 domains, finding that baseline harnesses stagnate while \name improves on 6 tasks as we scale up the number of Qwen3.8-27B agents.
On ProgramBench \texttt{pandoc} tasks, teams of 8 agents surpass Claude Opus~5.5 on its own, and a team of 128 agents passes 53\% of \texttt{pandoc}'s hidden tests, compared with 35\% for a single Claude Opus~5.5 in the Claude Code harness. 
Moreover, \name works for more capable models such as DeepSeek-V4.1-Flash. By analyzing agent logs, we find that small agents can organize themselves, setting their own coordination rules and taking on specialized roles.

\end{abstract}

\section{Introduction}
\label{sec:intro}

\begin{figure}[!t]
    \centering
    \includegraphics[width=\linewidth]{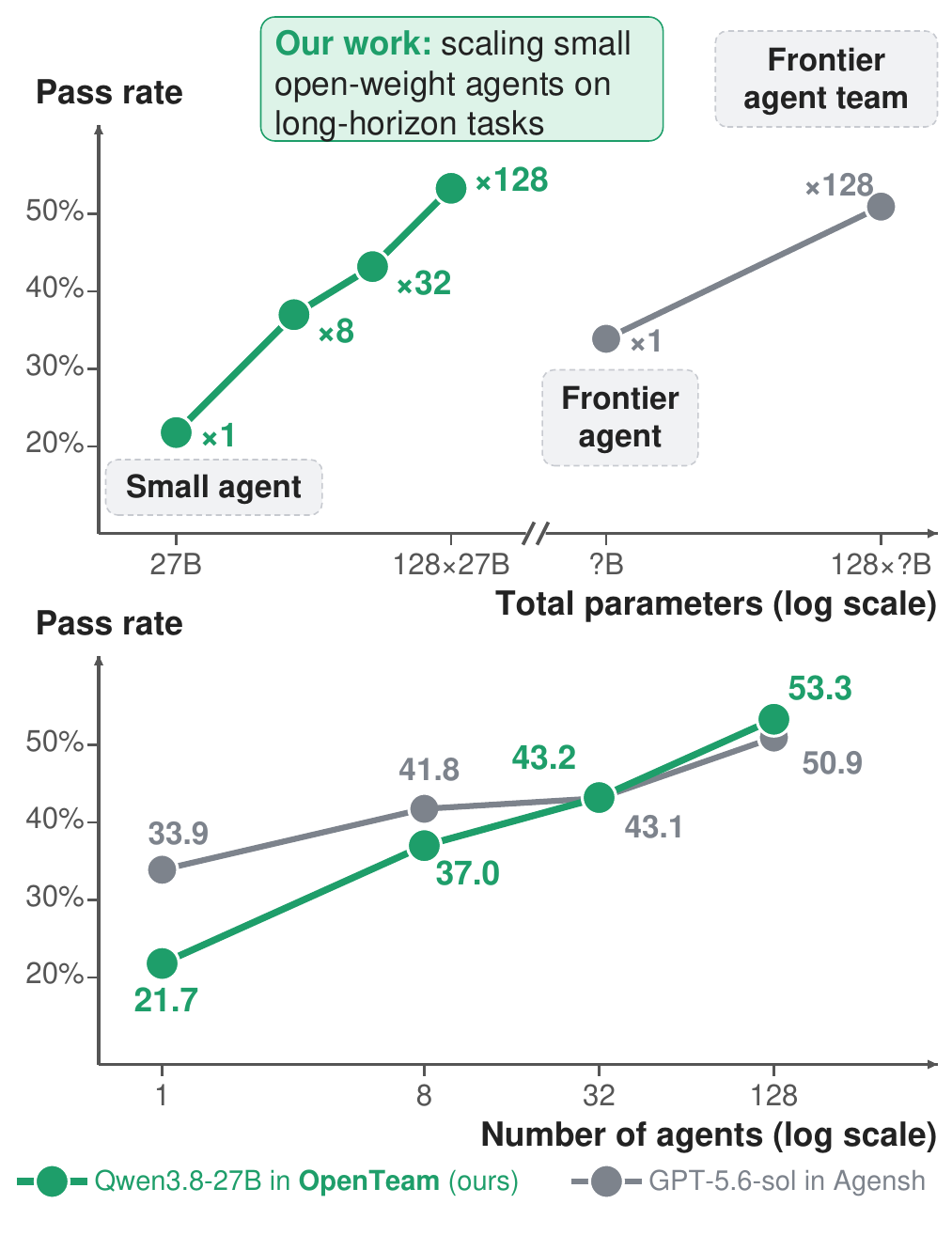}
    \vspace{-1.5em}
    \caption{Prior work has studied single agents backed by models of varying sizes, or teams of agents backed by frontier models. We instead ask how far a team of smaller, open-weight agents can go on long-horizon tasks, and what kinds of problems can be tackled by scaling up the number of these agents. 
    The y-axes show pass rate on ProgramBench (\texttt{pandoc}) after 6 hours, compared to total parameters \textbf{(top)} and the number of agents \textbf{(bottom)}. 
    GPT-5.6-sol results are reported by \citet{zhan2026agenshscalingorganizationalintelligence} with their Agensh harness. 
    Qwen3.8-27B results are from \name.
    }
    \vspace{-0.5em}
    \label{fig:teaser}
\end{figure}

\begin{figure*}[ht]
    \centering
    \includegraphics[width=\linewidth]{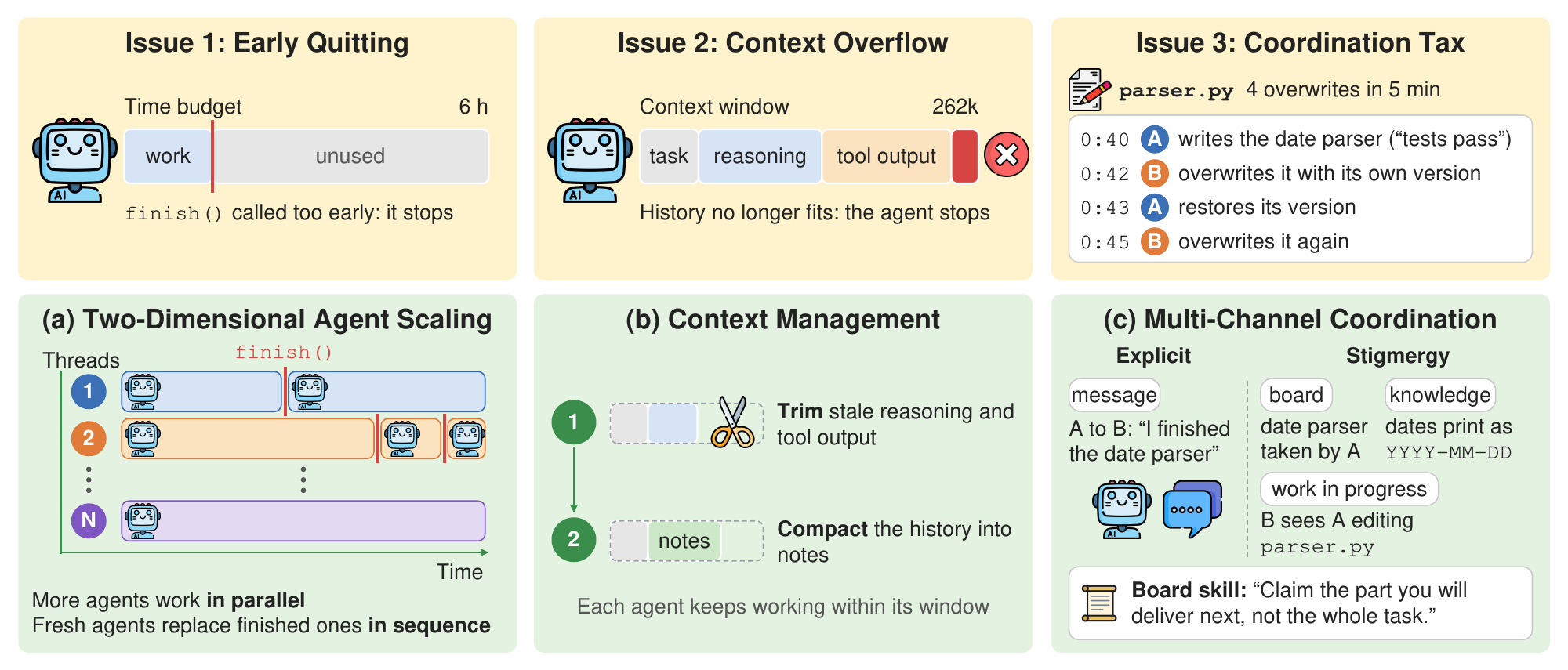}
    \caption{\textbf{Top:} Three key issues that limit teams of small open-weight agents. (1)~Early quitting: an agent calls \texttt{finish()} too early and stops while most of the budget remains.
    (2)~Context overflow: an agent's window fills with reasoning and tool output, and the agent stops early.
    (3)~Coordination tax: without a coordinator, agents compete and overwrite each other's work.
    \textbf{Bottom:} \name is designed to address these limitations.
    (a)~Two-dimensional agent scaling: $N$ threads of sequential agents work in parallel. Each horizontal bar is one agent; when an agent calls \texttt{finish()}, a fresh agent with an empty history takes over its thread.
    (b)~Context management trims stale history and compacts it into notes, so each agent keeps working within its window.
    (c)~Multi-channel coordination: agents coordinate through messages and a shared board, and through stigmergy (signals left in the shared environment). We additionally teach agents how to use our harness via skills, such as the board skill shown here.
    }
    \label{fig:main}
\end{figure*}

Large language model (LLM) agents have made rapid progress on real-world
tasks such as software engineering and command-line work~\citep{kwa2025measuring,merrill2026terminalbenchbenchmarkingagentshard}. However, individual agents still
struggle on long-horizon tasks that involve a large volume of work, 
such as rebuilding a software program from scratch~\citep{yang2026programbenchlanguagemodelsrebuild} or proving the
theorems of an entire mathematical library~\citep{poiroux-etal-2025-rlmeval}. On such tasks, a single agent runs out of
context before the work is done~\citep{sinha2026the}.
Scaling the number of agents has therefore emerged as a new axis for pushing the limits of agent capability~\citep{li2024moreagents,qian2025scaling}.

Coordinating a large group of agents remains an open problem. Decentralized teams have long been an appealing solution, letting agents organize themselves through a shared environment and state~\citep{erman1980hearsay,1625995.1626060,mao2026decentralizedmultiagentsystemsshared,zhan2026agenshscalingorganizationalintelligence}. 
This approach avoids requiring a single orchestrator or integrator to hold the whole project in its context and prevents bottlenecks on long-horizon tasks~\citep{zhu2026recognize,cursor2026longrunning}.
Prior work has introduced harnesses for improving decentralized LLM agent teams \citep{zhan2026agenshscalingorganizationalintelligence, mao2026decentralizedmultiagentsystemsshared} -- however, this prior work generally studies proprietary models, 
which sit at the far end of both the performance and (most likely) the total parameter dimensions in \cref{fig:teaser}.\footnote{We say likely here, as even the exact size of proprietary frontier models is not publicly available.}

Studying decentralized teams with exclusively proprietary models has a number of major drawbacks. 
First, using proprietary models limits the analysis we can do: these models can generally only be analyzed in terms of their final outputs and not their activations, parameters, or intermediate outputs.
Second, proprietary runs are hard to reproduce (e.g., due to model deprecation) and are often prohibitively expensive.\footnote{For example, a single experiment in which \citet{anthropic2026ccompiler} built a C compiler took 16 Claude Opus~4.6 agents 2 weeks,
nearly 2{,}000 sessions and about \$20{,}000 in API costs.} 
Third, using exclusively API-based models precludes studying anything below the level of the API, such as how to efficiently serve models used in large multi-agent deployments. 
Smaller, open-weight models avoid these problems: they can be served cheaply and locally and the whole system can be inspected and reproduced. 
We therefore study scaling up while scaling down, asking \emph{how far a team of small open-weight agents can go, and what kinds of problems can be tackled by scaling the team size.}

We hypothesize that harnesses built for frontier models rely on abilities that small models lack, such as staying on a task for hours, having long context windows, and coordinating with teammates. 
These shortcomings are reflected in their performance: we find that naively dropping open-weight models into harnesses designed for proprietary models does not work well. We test harnesses reported to scale with proprietary models in \cref{fig:baselines}:
Agensh~\citep{zhan2026agenshscalingorganizationalintelligence},
DeLM~\citep{mao2026decentralizedmultiagentsystemsshared}, and Claude Code agent teams, finding they stagnate when using smaller, open-weight agents.
Take, for example, ProgramBench's \texttt{pandoc} task~\citep{yang2026programbenchlanguagemodelsrebuild}, in which agents rebuild the \texttt{pandoc} document converter from its executable and documentation and are graded by hidden tests.
Keeping the harness the same and swapping in Qwen3.8-27B~\citep{qwen38} roughly halves the pass rate. 
Agensh drops from 41.8\% with 8 GPT-5.6-sol agents to 19.7\% with 8 Qwen agents, 
and DeLM from 50.0\% with 4 Claude Opus~5.5 agents to 20.3\% with 8 Qwen agents, both dropping slightly below a single Qwen agent in \name (21.7\%).

\textbf{Thus, to unlock scalable, open-source, reproducible research on agent teams, we need harnesses built for smaller open-weight models,} which differ in capabilities and behavior from frontier models.
Examining the baseline runs, we find that small models struggle in three ways, illustrated in \cref{fig:main} (top). Small agents quit tasks early,
each agent's context window fills long before the task is done, and decentralized teams pay a high coordination tax.
To close this gap, we introduce \name, a harness for agent teams that works across model families and addresses each of these issues (\cref{fig:main}, bottom).

First,
motivated by the finding that small agents tend to end their tasks prematurely~\citep{cemri2025why},
we introduce \textbf{two-dimensional multi-agent scaling}. 
Beyond the number of agents that work in parallel, we also scale sequentially over
time, as each agent that declares its task done is replaced by a fresh agent in its thread, which resumes until a time budget is reached.
Moreover, building on our preliminary study (\cref{app:prelim}) showing that, without context management, a single agent on \texttt{pandoc} fills its context window and stops after about 12 minutes on average,
\name manages context in two tiers, first trimming stale reasoning and tool outputs and then compacting history into notes. 
Finally, to mitigate the coordination tax -- which is manifested by agents duplicating each other's work, acting on stale views of the shared state, and overwriting each other's changes~\citep{khatua2026cooperbench,mediratta2026decentralizedmultiagentcoordinationcommunication} -- 
\name lets agents coordinate both explicitly and implicitly and furnishes them with coordination skills, which are loaded on-demand.
Agents can send direct messages, post on a shared board of plans and claims, or communicate via stigmergy~\citep{pal2026swarmworldstigmergictechnologicalevolution}, i.e., signals left in the shared environment such as commits, work in progress and findings recorded in a knowledge base. 

We test \name on 8 tasks across 6 domains:
rebuilding 3 programs from ProgramBench~\citep{yang2026programbenchlanguagemodelsrebuild} (the document converter \texttt{pandoc}, the Markdown linter \texttt{rumdl} and the static analyzer \texttt{cppcheck}); speeding up
GPT-2 kernels~\citep{ouyang2025kernelbench}; proving a Lean~4
library~\citep{degenne2024testinglowerbounds,poiroux-etal-2025-rlmeval}; reviewing the contracts and financial records of an oil-and-gas merger for due
diligence~\citep{harveylab2026};
answering deep-research questions over a fixed web corpus from BrowseComp-Plus~\citep{chen2025browsecompplus};
and solving short crafting tasks from
PlanCraft~\citep{dagan2025plancraft}.
We test teams of 1, 8
and 32 Qwen3.8-27B agents, 
each sharing one 4-GPU server and the same wall-clock budget, 
and on \texttt{pandoc} we scale further to 128 agents.
Unlike in baseline harnesses, scaling from 1 to 8 agents in \name helps on 6/8 tasks (\cref{tab:main}), and scaling to 32 further improves on 5/6 of those tasks. 
On \texttt{pandoc}, 32 agents pass 43.2\% of the hidden tests, compared with 35.2\% for Claude Code running Claude Opus~5.5
alone, and 128 agents pass 53\%. On \texttt{rumdl}, 32 agents pass 87.1\%, compared with 76.9\% for
Claude Opus~5.5. The only task where 32 agents do not improve over 8 agents is the GPT-2 kernel, where both teams saturate and 32 agents end slightly below 8.
The scaling trends carry over to DeepSeek-V4.1-Flash~\citep{deepseekai2026deepseekv4}, whose team of 8 also beats Claude Opus~5.5 on \texttt{pandoc}, and whose team of 32 reaches 60\%.

We examine where these gains come from by removing parts of \name (\cref{sec:ablation}) and analyzing team traces (\cref{sec:analysis}). 
We find context management to be the precondition for any agent to keep working for hours. Without context management, nearly all agents fill their context windows within 30 minutes and lose their uncommitted changes.
Similarly, replacement keeps the team exploring late in the run, since the fresh agents often claim parts of the task that no one has started. 
The effects compound over time: with replacement off, the team's performance gap to the full harness grows over time, from 2.2 points at 3 hours to 6.4 points at 6 hours.
Coordination keeps agents from colliding on the same work: for example, with coordination off, the 8-agent \texttt{pandoc} team builds 2 rival implementations, passing 31.3\% of \texttt{pandoc}'s tests compared to 37.0\% with coordination.
Moreover, teams coordinate mostly through the shared environment rather than explicit messages: turning off direct messages barely affects the result, while turning off all coordination channels costs several times more (\cref{sec:ablation}).

In our behavior analysis (\cref{sec:analysis}), we trace where the team's gain comes from and find emergent behaviors, such as teams setting rules of their own.
We further investigate failure cases in which adding agents does not help.
Such failures arise when the model lacks knowledge the task needs, as on \texttt{cppcheck}, as well as when a single agent can already finish the task, as on PlanCraft, where extra agents only get in each other's way. We also describe open questions for future work that our open-source harness and experimental results enable the community to explore.

\section{Related Work}
\label{sec:related}
Our work draws on two directions of research: (1) how to scale LLM agent teams on long-horizon task, both by adding more agents and by keeping each agent working longer, and (2) how the agents in a team communicate and coordinate, from hand-designed structures, central orchestrators to decentralized teams.

\subsection{Scaling LLM Agent Teams on Long-Horizon Tasks}
LLMs struggle on long-horizon tasks because the task length can exceed the LLM's context window~\citep{zhang2024chain,lindenbauer2025complexity}, performance degrades as their context grows~\citep{hong2025context}, and errors pile up over long trajectories~\citep{kwa2025measuring,sinha2026the}.
Coding harnesses can keep an agent
going via context management, for example by hiding old tool output or summarizing its
history~\citep{yang2024sweagent,wang2025openhands,lindenbauer2025complexity}.
The context management in \cref{sec:cm} uses the same kind of mechanism, but a single agent is still limited to one context window. 

Adding agents adds context windows, either in sequence, with one agent working after another, or in parallel, with several agents working at once.
In both cases, agents build on each other's progress through shared state and cumulative artifacts~\citep{10.1145/3786335.3813138,park2026scalingdiscovery}. Prior work has scaled proprietary agent teams to hundreds or thousands of agents, showing that performance can keep improving as agents are added~\citep{qian2025scaling,zhan2026agenshscalingorganizationalintelligence}.
With frontier models, agent teams have built a web browser~\citep{cursor2026longrunning} and a C compiler~\citep{anthropic2026ccompiler}, and resolved open mathematical problems~\citep{openai2026navierstokes}. 
Prior and concurrent attempts have been made to scale teams of small open-weight models.
\citet{qi2026scalingmultiagentintelligencesubstratecentric} scale Qwen3.5-9B on tasks such as resolving individual GitHub issues in SWE-bench Verified, measuring whether any agent finds a correct solution. \citet{wang2026testtimecomputescalesbetter} examine how to decide the agent team size with an external verifier. In contrast, we study how large teams of small open-weight models scale on long-horizon tasks such as building the entire software program from scratch. In our setting, the team builds a single deliverable with no access to an external verifier for solution selection.

\subsection{Agent Communication and Coordination}
Communication and coordination have long been central problems in multi-agent systems~\citep{dorri2018multi}. Classical approaches rely on manually designed mechanisms, such as task negotiation~\citep{smith1980contract}, plan sharing~\citep{1625995.1626060}, and blackboard architectures~\citep{erman1980hearsay}. In contrast, multi-agent reinforcement learning enables agents to learn to coordinate through interaction~\citep{yuan2023survey}, either implicitly through cooperative policy learning~\citep{rashid2018qmix,yu2022surprising} or explicitly through learned communication protocols~\citep{foerster2016learning,sukhbaatar2016learning,das2019tarmac}.

Like the classical approaches, many LLM-based multi-agent systems fix the workflow before the task starts. Agents play assigned roles in hand-crafted pipelines to mimic human organizations~\citep{hong2024metagpt,qian-etal-2024-chatdev,wu2024autogen,chen2025magicore}, or debate for a set number of rounds~\citep{du2024debate,chen2024reconcile, chen2024magdi}. Later work searches for the best agent topology for each
task~\citep{zhuge2024gptswarm,zhang2025maas}, or lets one orchestrator agent plan and hand out subtasks~\citep{fourney2024magentic,anthropic2025multiagent, chen2026skillbased}. In both cases, the structure of the agent system is decided by an external process: in the former, by a human developer, in the latter, by a central orchestrator. On long-horizon tasks, subtasks emerge as the work proceeds, which makes it hard to design the right structure in advance, and a single orchestrator can run out of context and become a single point of failure for the whole team. We therefore focus on decentralized systems which allow agents to organize themselves. 

Prior work on decentralized agents has found that this flexibility comes at a cost. 
Without a coordinator, coding agents working in
parallel on one codebase often underperform a single
agent~\citep{cemri2025why,khatua2026cooperbench,mediratta2026decentralizedmultiagentcoordinationcommunication}. Explicit communication via messaging can alleviate some of these challenges when a task cannot be cleanly decomposed, but it often imposes a high token cost and requires agreed-upon conventions~\citep{rizvi-martel2026benefits,marro2024agora}. Agents can also implicitly coordinate through the traces they leave in a shared environment, as ants do with pheromone trails. This stigmergy~\citep{theraulaz1999stigmergy} also emerges among language
agents~\citep{pal2026swarmworldstigmergictechnologicalevolution,shah2026gitswarmdecentralizedcompoundinginference}. 
Prior harnesses combine both explicit and implicit modes of communication, but mostly use proprietary models~\citep{mao2026decentralizedmultiagentsystemsshared,zhan2026agenshscalingorganizationalintelligence}.
We find that smaller models perform poorly in these harnesses and therefore ask how far adding agents goes when each agent is a small open-weight model.

\section{\name}
\label{sec:method}
\cref{sec:formulation} defines our team setting.
Each agent starts as a plain coding agent that we implement following mini-SWE-agent~\citep{yang2024sweagent}. It has a shell tool and works in its own
clone of a shared git repository.
Instances of this individual agent work both in parallel and in sequence (\cref{sec:replace}), context management keeps
each agent working within its window (\cref{sec:cm}), and
coordination lets the agents share the work (\cref{sec:coord}), with skills that teach the model the team's conventions (\cref{sec:skills}). \cref{alg:loop} describes one run of a team under \name. 

\begin{algorithm}[h]
  \caption{One episode of \name: $N$ threads work asynchronously on task $d$ until the time budget $T$ ends. 
  }
  \label{alg:loop}
  \renewcommand{\algorithmiccomment}[1]{\hfill{\footnotesize$\triangleright$~#1}}
  \small
  \begin{algorithmic}[1]
    \REQUIRE task $d$, number of threads $N$, policy $\pi_\theta$, context limit $B$, time budget $T$
    \STATE $t \gets 0$, \; $s_0 \gets$ initial shared state \COMMENT{\texttt{main}, board, knowledge}
    \FORALL{threads $i = 1, \dots, N$ \textbf{in parallel}}
     \STATE $k \gets 0$, \; $c_0^i \gets (\text{system prompt}, d)$ \COMMENT{initialize thread $i$}
        \WHILE[$t$ is the wall-clock time]{$t < T$}      
        \STATE $(\tau_k^i, a_k^i) \sim \pi_\theta(\cdot \mid c_k^i)$ \COMMENT{thought, action}
        \IF[replacement, \cref{sec:replace}]{$a_k^i = \texttt{finish()}$}
          \STATE $c_{k+1}^i \gets (\text{system prompt}, d)$, \; fresh clone of \texttt{main}
        \ELSE
          \STATE execute $a_k^i$ on $s_t$, observe $o_k^i$ \COMMENT{updates $s_t$}
          \STATE $m_k^i \gets$ messages and notices sent to $i$ \COMMENT{\cref{sec:coord}}
          \STATE $c \gets (c_k^i, \tau_k^i, a_k^i, o_k^i, m_k^i)$
          \STATE \textbf{if} $|c| > B$ \textbf{then} $c \gets \textsc{Trim}(c)$ \COMMENT{\cref{sec:cm}}
          \STATE \textbf{if} $|c| > B$ \textbf{then} $c \gets \textsc{Compact}(c)$
          \STATE $c_{k+1}^i \gets c$
        \ENDIF
        \STATE $k \gets k + 1$
        \ENDWHILE
      \ENDFOR
    \STATE \textbf{return} $R_d(s_T)$ \COMMENT{grade of \texttt{main}}
  \end{algorithmic}
\end{algorithm}

\subsection{Problem Formulation}
\label{sec:formulation}

We formulate LLM-agent collaboration as an asynchronous
variant of a decentralized partially observable Markov
decision process (Dec-POMDP)~\citep{bernstein2002complexity}.
Given a task description $d$, $N$ agent threads interact
asynchronously with a shared environment under a
wall-clock time budget $T$, and each thread hosts one agent at a time. An agent harness $\mathcal H$ defines the actions available to each agent, as listed in \cref{tab:commands}, and manages the local context of each thread.

All agents share the same LLM policy $\pi_\theta$. At its $k$-th decision step, the agent in thread $i$ samples a reasoning
trace $\tau_k^i$ and an action $a_k^i$ from $\pi_\theta$:
\begin{equation}
    (\tau_k^i, a_k^i) \sim \pi_\theta(\cdot \mid c_k^i),
\end{equation}
where $c_k^i$ is its local context, consisting of the task description and a bounded representation of its interaction history. Each thread runs its own loop asynchronously,  and the harness $\mathcal{H}$ connects the shared LLM policy to the environment. It executes $a_k^i$ as soon as the model returns it. $\mathcal{H}$ then returns the observation $o_k^i$ together with messages $m_k^i$. The context evolves according to the following update rule
\begin{equation}
    c_{k+1}^i =
    f_{\mathcal{H}}(c_k^i, \tau_k^i, a_k^i, o_k^i, m_k^i).
\end{equation}
The harness $\mathcal{H}$ determines what each agent observes, what stays in its context, ensuring $\lvert c_k^i \rvert \leq B$ tokens and when an agent is replaced by a fresh one.

Let $s_T$ denote the shared environment state at the end
of the time budget. The team's deliverable is the \texttt{main} branch of a shared \texttt{git} repository in $s_T$, and $R_d(s_T)$ the task-specific
evaluation score of the resulting deliverable.
The team performance is defined as
\begin{equation}
    J(N, \mathcal{H}) =
    \mathbb{E}_{\pi_\theta,\mathcal{H}}
    [R_d(s_T)].
\end{equation}
With $\theta$, $B$, and $T$ fixed, our goal is to design
a harness $\mathcal{H}$ that enables effective scaling
of $J(N,\mathcal{H})$ with team size $N$.

\subsection{Two-Dimensional Agent Scaling}
\label{sec:replace}
We scale a team along two dimensions, the number of agent threads  $N$ that work in parallel and the agents that follow one another in each thread over time.
At step $k$, thread $i$ hosts only one agent, which acts on its own context $c_k^i$.
The agent can stop long before the time budget $T$ ends, for example by calling \texttt{finish()} 
as soon as it predicts the task is done~\citep{cemri2025why}. 
When its action $a_k^i$ is \texttt{finish()}, the harness $\mathcal{H}$ starts a fresh agent in the same thread with $c_{k+1}^i = (\text{system prompt}, d)$ and a fresh clone of \texttt{main}, so all $N$ threads stay at work until $T$.
Even our ``single agent'' ($N=1$) setting features multiple sequential agents over time.
Agents finish at different times, so a new agent often works alongside teammates in other threads that started long before it. 
The new agent picks up the team's progress by inspecting the shared environment state $s_t$, such as the repository and the knowledge base, and compares the current work with the task description $d$, so it explores again and opens new subtasks late in the
run (\cref{sec:analysis-gain}). The shared state thus carries each agent's work to the agents that follow it.

\subsection{Multi-Channel Coordination}
\label{sec:coord}
Each agent observes only its own part $o_k^i$ of the shared state $s_t$, which can miss what teammates have done or plan to do. \name lets agents coordinate in two ways. They coordinate mostly through stigmergy, leaving traces in the shared environment that guide their teammates' later actions~\citep{theraulaz1999stigmergy}. Some traces are the work itself, in the shared repository, and others are notes about the work, on a shared board and in a knowledge base. Agents also talk to each other through direct messages.
The harness pushes only direct messages and short notices about an agent's own files into its context, and the agent reads everything else on demand.

\paragraph{Version control.} We use \texttt{git} to manage artifacts, and coordinate agents in using shared repositories.
Specifically, the \texttt{main} branch of the repository
holds the team's deliverable, such as the program in ProgramBench or the report in the due diligence task, and only \texttt{main} is graded. The repository accepts only fast-forward pushes, meaning that pushes are incorporated only after the agent has merged its teammates' latest commits and resolved any conflicts. This rule also ensures that pushes cannot overwrite a teammate's work. The team thus integrates its work continuously, with no single-agent bottlenecks stemming from a final merge, vote, or integrator. 
Since agents work in their own clone of the repository, they cannot access teammates' workspace. After every command, the harness therefore mirrors each agent's work in progress to a read-only branch that teammates can see. This live mirror enables agents to build on each other's code easily. 

\paragraph{Shared board and knowledge base.} Agents post plans on a shared board, 
so that the team divides the work before two agents build the same part. We follow the four-role team opening prompt in DeLM~\citep{mao2026decentralizedmultiagentsystemsshared}; see appendix \cref{lst:directions} for details. 
Agents then claim items on the board one at a time, and the board rejects claims on any items that are already claimed by teammates.
Findings that are not code, such as a rule found (in the case of ProgramBench) or 
a fact found (in the case of BrowseComp-Plus) are added to a shared knowledge base, where teammates can find and reuse
them~\citep{shao2026contextlanguagemodels}. 

\paragraph{Notifications of overlapping work.}
When a teammate starts changing a file that an agent is working on, or pushes a change to such a file, the harness adds a one-line notice to the agent's next tool result, so agents are aware of the overlap before the two changes conflict.

\paragraph{Direct messages.} Agents also communicate explicitly through direct messages. The \texttt{send(text, to)} action sends a message to the team, to named teammates, or to every agent working on a file, through the Slack-style channels of GlossoGen~\citep{stengeleskin2026glossogenemergentlanguagecomplex}. The harness delivers the message in each recipient's next tool result as $m_k^i$, and wakes it if it is waiting.
\subsection{Context Management}
\label{sec:cm}

Small models run out of context long before they finish the task, making context management key to keeping agents active for the whole time budget. In a preliminary experiment (\cref{app:prelim}), we run a single agent and a team of 8 on \texttt{pandoc} for 30 minutes, with and without context management. Without it, each agent stops once its context window is full, a single agent after about 12 minutes on average, while with it both work for the whole 30 minutes. Based on this finding, we use two mechanisms to shrink each agent's history as it grows.
\textbf{Trim:} when the history passes a token threshold, the harness drops the reasoning and tool output of earlier replies, keeping the agent's decisions and the latest steps intact, following the design of \citet{yang2024sweagent}.
\textbf{Compact:} when trimming is not enough, the harness asks the agent to write notes on its progress and plans, which replace the old history, and keeps only the agent's last step~\citep{hong2024metagpt}.
Together, trimming and compaction keep an agent's history within its window for as long as the agent works, which makes even a single small agent with a shorter context window useful on a long-horizon task. \Cref{alg:cm} in the appendix gives both procedures with their parameters.

\subsection{Skills}
\label{sec:skills}
Coordination relies on conventions that the base model was not trained on.
We keep model parameters $\theta$  fixed, 
instead teaching the model these conventions at inference time through skills.
These are short guides, each written for one situation the agent will meet. Team skills teach the coordination rules and give the team's conventions, such as where each kind
of information belongs, when to claim work on the board and when to release a claim that overlaps a teammate's, and
how to merge rather than overwrite after a push is rejected. Task skills give the general workflow for one kind of task, such
as probing the reference program in ProgramBench or the proof loop in Lean. Unlike the system prompt, a skill appears only when its situation arises~\citep{anthropic2025agentskills}. \Cref{app:prompts} lists every prompt and skill of \name, and \cref{tab:skills} when each skill is exposed.
\section{Experiments}
\label{sec:experiments}

We design our experiments to test three hypotheses.
\textbf{(H1)}~With \name, adding small open-weight agents improves performance on long-horizon tasks across domains, and the trend carries over to a stronger model (\cref{sec:main-results}).
\textbf{(H2)}~Harnesses built for frontier models do not scale with small agents (\cref{sec:baselines}).
\textbf{(H3)}~Each technique of \name, two-dimensional agent scaling, context management and multi-channel coordination, contributes to the gain (\cref{sec:ablation}).
\Cref{sec:analysis} then uses the agents' traces to show where the gains come from and when they fail.

\subsection{Setup}
\begin{table}[t]
  \centering
  \caption{Tasks we test \name on.
  Budget shows the wall-clock time allowed per episode (per question for BrowseComp-Plus, per task for PlanCraft).}
  \label{tab:tasks}
  \small
  \setlength{\tabcolsep}{2pt}
  \begin{tabular}{@{}llr@{}}
    \toprule
    Task  & Metric & Budget \\
    \midrule
    \texttt{pandoc}  & \% tests passed (out of 5{,}214) & 6\,h \\
    \texttt{rumdl}  & \% tests passed (out of 3{,}322) & 6\,h \\
    \texttt{cppcheck}  & \% tests passed (out of 2{,}126) & 6\,h \\
    GPT-2 kernel  & speedup over PyTorch eager & 6\,h \\
    TLB (Lean 4) & \% theorems proved (out of 1{,}010) & 6\,h \\
    Due Diligence  & \% criteria passed (out of 438) & 2\,h \\
    BrowseComp-Plus & \% correct answers (out of 100) & 0.5\,h \\
    PlanCraft  & tasks completed (out of 117) & 0.25\,h \\
    \bottomrule
  \end{tabular}
\end{table}
\begin{figure*}[ht]
    \centering
    \includegraphics[width=\linewidth]{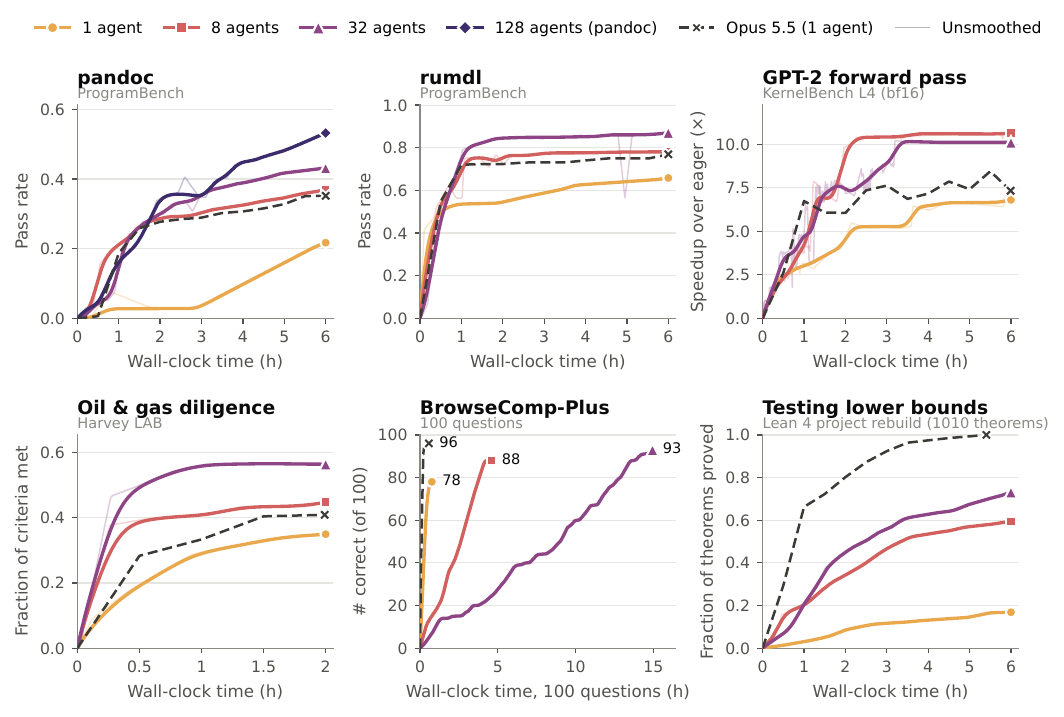}
    \caption{Pass rate over wall-clock time for teams of 1, 8 and 32 Qwen3.8-27B
    agents, and 128 agents on \texttt{pandoc}. Teams of up to 32 agents share the same
    4-GPU server; the 128-agent team is served by 5 such servers. For
    BrowseComp-Plus, the x-axis is the wall-clock time of the whole batch of 100
    questions (32 at a time for 1 agent, 4 at a time for 8 and one at a time
    for 32, so every arm keeps about 32 agents active on the server at a time), and each line ends
    when its batch ends. 
    For the GPT-2 kernel, the y-axis is the
    speedup over PyTorch eager. Markers show the final value. In every panel, the dashed black line is Claude
    Code with Claude Opus~5.5 as a single agent. On Lean it ends where Opus ended its session. Faint lines are unsmoothed.
    }
    \label{fig:main results}
\end{figure*}
\paragraph{Tasks and evaluation.}
\label{sec:tasks}
We evaluate on 8 tasks from 6 domains, as listed in \cref{tab:tasks}: rebuilding the programs
\texttt{pandoc}, \texttt{rumdl} and \texttt{cppcheck} from their compiled binary and documentation in
ProgramBench~\citep{yang2026programbenchlanguagemodelsrebuild}, speeding up the GPT-2 forward
pass in KernelBench~\citep{ouyang2025kernelbench}, re-proving the theorems of a Lean~4
library~\citep{degenne2024testinglowerbounds,poiroux-etal-2025-rlmeval}, writing a due-diligence report from the contracts and financial records of an
oil-and-gas merger~\citep{harveylab2026}, answering a subset of BrowseComp-Plus questions from a fixed
corpus~\citep{chen2025browsecompplus}, and solving short crafting tasks from
PlanCraft~\citep{dagan2025plancraft}. 
Teams deliver one artifact in a shared repository for grading, which we score with each task's official grader.
Each task comes with its own metric (\cref{tab:tasks}), which we report over wall-clock time and at the end of the
time budget. \cref{app:tasks} gives the details of each task and the grader.

\paragraph{Model and serving.}
We compare teams of 1, 8 and 32 agents on every task, and scale \texttt{pandoc} further to 128 agents. All agents
run Qwen3.8-27B~\citep{qwen38} in thinking mode with the official sampling settings, a 262k-token context window and
at most 32k output tokens per reply. Each run has one SGLang server~\citep{zheng2024sglang} on a single node
with 4 NVIDIA GB200 GPUs with 185\,GB of memory each;
only the 128-agent run uses more (5 nodes). To test whether the trends carry over to a stronger
model, we repeat \texttt{pandoc} with DeepSeek-V4.1-Flash~\citep{deepseekai2026deepseekv4}, whose 32-agent run uses
2 nodes. Teams of 1, 8 and 32 agents thus get the same 4-GPU node for the same time budget. \Cref{app:imple} gives the serving details of every run.

\subsection{Main Results}
\label{sec:main-results}

\begin{table}[t]
  \centering
  \caption{Final results by team size, in each task's own metric: percentage of tests, theorems or rubric criteria
  passed; GPT-2 kernel: speedup over PyTorch eager; BrowseComp-Plus: questions answered correctly out of 100;
  PlanCraft: tasks solved out of 117. The best team size for each task is in \textbf{bold}. The last column is Claude Code with
  Claude Opus~5.5 as a single agent.
  }
  \label{tab:main}
  \small
  \setlength{\tabcolsep}{3.5pt}
  \begin{tabular}{@{}lrrr|r@{}}
    \toprule
    Task & 1 agent & 8 agents & 32 agents & Opus~5.5 \\
    \midrule
    \multicolumn{4}{@{}l}{\textit{Qwen3.8-27B}} & \\
    \texttt{pandoc} & 21.7 & 37.0 & \textbf{43.2} & 35.2 \\
    \texttt{rumdl} & 65.9 & 78.1 & \textbf{87.1} & 76.9 \\
    \texttt{cppcheck} & \textbf{6.3} & 5.7 & 5.8 & 28.8 \\
    GPT-2 kernel & 6.81 & \textbf{10.65} & 10.11 & 7.33 \\
    TLB (Lean) & 16.8 & 59.5 & \textbf{73.2} & 100.0 \\
    Diligence & 34.9 & 44.7 & \textbf{56.4} & 43.4 \\
    BrowseComp-Plus & 78 & 88 & \textbf{93} & 96 \\
    PlanCraft & \textbf{107} & 104 & 94 & -- \\
    \midrule
    \multicolumn{4}{@{}l}{\textit{DeepSeek-V4.1-Flash}} & \\
    \texttt{pandoc} & 28.4 & 42.5 & \textbf{60.2} & 35.2 \\
    \bottomrule
  \end{tabular}
\end{table}

\begin{figure}[t]
    \centering
    \includegraphics[width=\linewidth]{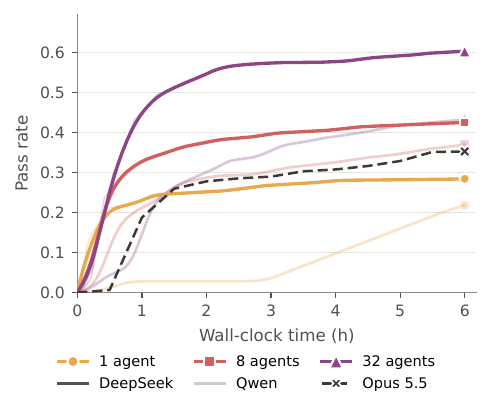}
    \caption{\texttt{pandoc} pass rate on the hidden tests over 6 hours. Color shows the number of agents, solid lines are DeepSeek-V4.1-Flash and light lines are Qwen3.8-27B. The dashed black line is Claude Code with Claude Opus~5.5 as a single agent. 
    }
    \label{fig:ds_pandoc}
\end{figure}

\paragraph{\name improves performance with more agents and matches or outperforms a solo frontier agent.}
Adding agents raises the score on 6 of the 8 tasks (\cref{tab:main,fig:main results}). On 5 of them, 8
agents beat 1 and 32 agents beat 8; on the GPT-2 kernel, both teams approach the speedup the task allows and 32
agents end slightly below 8. 
Conversely, on \texttt{cppcheck} and PlanCraft, adding agents does not help (further analysis in \cref{sec:analysis-fail}). On \texttt{pandoc}, Claude Code running Claude Opus~5.5 alone
in our sandbox passes 35.2\% of the hidden tests, and 8 Qwen3.8-27B agents already pass 37.0\%, 32 agents 43.2\% and
128 agents 53.3\%. On \texttt{rumdl}, Claude Opus~5.5 passes 76.9\%, and 32 agents pass 87.1\%. The trend carries over to DeepSeek-V4.1-Flash (\cref{fig:ds_pandoc}):
8 agents already pass Claude Opus~5.5 on \texttt{pandoc} (42.5\%), and 32 agents reach 60.2\%, more than 128
Qwen3.8-27B agents. 
Notably, these two models coordinate differently: DeepSeek teams send more messages, and Qwen teams
write more knowledge records (\cref{app:model-compare}).
\begin{figure}[h]
    \centering
    \includegraphics[width=\linewidth]{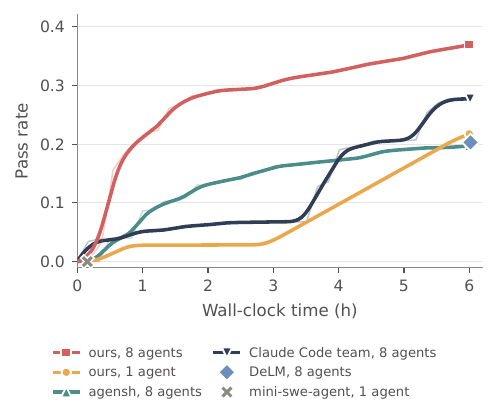}
    \caption{\name against other harnesses on \texttt{pandoc} with Qwen3.8-27B base model. All agent teams are running in the number of 8 agents. Our single agent is shown for reference.}
    \label{fig:baselines}
\end{figure}
\paragraph{Teams offer diverse benefits to different tasks.}
The size of the gain follows from how work can be divided. On Lean, each theorem can be proved and checked separately, 
and thus the team's scaling curve is consistent and clean, with few fluctuations in the unsmoothed curve. 
The legal due diligence rubric can be split in much the same way, and here 32 agents add a further 11.7 points over 8 agents. 
On \texttt{pandoc} and
\texttt{rumdl}, the agents must build one program together. Here, 32 agents double the single
agent's pass rate on \texttt{pandoc} (43.2\% against 21.7\%) and add 21 points on \texttt{rumdl} (from 65.9\% to 87.1\%). 
Much of the gain lies in the team's ability to explore quickly and access parts of the problem that the single agent cannot reach alone: 8 and 32 agent-teams reach the single agent's final performance within about 1.4 hours of the alloted 6 hours on \texttt{pandoc}, \texttt{rumdl}, the GPT-2 kernel, and Lean, 
and within 0.5 hours of the allotted 2 hours on due diligence. 
However, scaling comes with a startup cost: when scaling up from 8 to 32 agents, we find that larger teams need time to organize at the beginning. 
On \texttt{pandoc} and \texttt{rumdl}, 32 agents start more slowly than 8 but catch up within 2 hours, 
and achieve high hidden test pass rate in the end. BrowseComp-Plus shows a different pattern of cooperation. The team first split the search based on the question's constraints, merging their findings into one short answer at the end. 
Along the way, they check each other's intermediate candidates and rule out wrong assumptions. 
Several agents then confirm the final answer before submitting. 
As a result, 32 agents take longer but achieve a higher accuracy than the single agent.

\paragraph{Coordination costs more as teams grow and the work couples.} 
Over a whole run, larger teams generate more output tokens and reach higher scores, but they use these tokens less efficiently (\cref{fig:scaling-tokens}). To reach the single agent's final score, 32 agents spend about 2.1$\times$ on \texttt{pandoc}, 2.7$\times$ on \texttt{rumdl} and 2.6$\times$ on Lean. The extra cost comes from coordination through the board, the knowledge base and messages and from synchronizing code with teammates through \texttt{git}. The share of tokens spent on coordination and synchronization grows with team size on every task. On \texttt{rumdl}, coordination and synchronization take 22.7\% of the tokens of 32 agents, close to the 26.8\% they spend exploring the task. On the GPT-2 kernel, where every agent changes the same forward pass, this coordination overhead is larger. The percentage of token for coordination rises from 34.7\% with 8 agents to 48.1\% with 32 agents.

\subsection{Comparison to Baseline Harnesses}
\label{sec:baselines}

We compare \name on \texttt{pandoc} with three baseline multi-agent harnesses,
DeLM~\citep{mao2026decentralizedmultiagentsystemsshared},
Agensh~\citep{zhan2026agenshscalingorganizationalintelligence} and Claude Code agent teams~\citep{anthropic2026agentteams}, each running 8 Qwen3.8-27B agents for 6 hours on the same server and evaluated by the same grader. We also show mini-SWE-agent, the base of \name and the single-agent harness that ProgramBench uses. Our single agent in \name is shown for reference.
With 8 agents, \name passes 37.0\% of the hidden tests, against 27.7\% for Claude Code agent teams, 19.7\% for Agensh,
and 20.3\% for DeLM
(\cref{fig:baselines}).

Examining the baseline performance more closely,
we observe that the baselines fall short because their agents cannot build on each other's code while they work.
In DeLM and
Agensh, each agent writes code in isolation, in its own copy of the workspace or on its own branch, and the parts
meet only when they are merged: at the end of the run in DeLM and through pull requests in Agensh. Until then, every
agent works against an outdated version of the program, and in DeLM the final result is limited by what a single agent can merge in the last minutes. Claude Code agent teams share one workspace but route all coordination through the lead agent.
Each teammate correctly reports to the lead, but instead of coordinating the teammates, the lead works on the task itself, ignoring the messages until 5 hours into the run. The lead thus becomes a single point of failure in the centralized harness.
\name removes both obstacles.  It accepts every agent's fast-forward pushes to the same \texttt{main} and mirrors each agent's work in progress to a branch that teammates can read. This means that the team integrates continuously, and no agent has to merge or direct the work of the others.

Context management is the precondition for any of this. mini-SWE-agent exceeds its context window after 9 minutes and submits nothing, while a single agent in \name with full context management works for the whole 6 hours and passes 21.7\%, slightly more than the DeLM and Agensh in the team of 8 agents.

\subsection{Ablation Study}
\label{sec:ablation}
\begin{figure}[t]
    \centering
    \includegraphics[width=\linewidth]{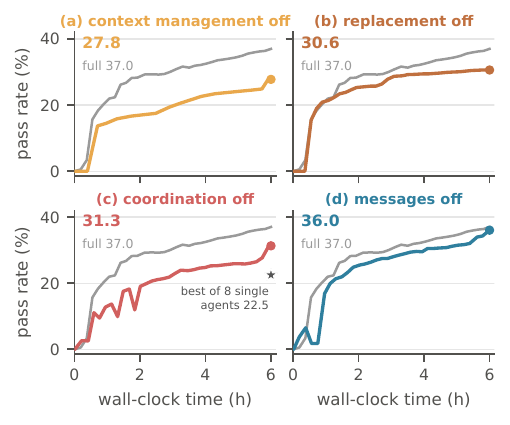}
    \caption{Ablations with 8 agents on \texttt{pandoc}: pass rate on the hidden tests over 6 hours. Each panel
    turns off one part of \name and compares it with the full harness (gray): (a)\textbf{~context management}, where a fresh agent replaces each agent whose context window is full;
    (b)\textbf{~replacement}, where each thread keeps only its first agent; (c)\textbf{~all coordination}, where agents share only the repository (the star is
    the best of 8 independent single agents); and (d)\textbf{~direct messages}, where agents can only communicate through the harness.}
    \label{fig:ablation}
\end{figure}

We ablate each part of \name in turn, with 8 agents on \texttt{pandoc} (\cref{fig:ablation}). The ablation of skills is in \cref{app:skill-ablation}.

\paragraph{Context management.}
In the preliminary study (\cref{app:prelim}), a single agent without trimming and compaction fills its context window after about 12 minutes on average. \Cref{fig:ablation}a turns off context management for 8 agents but keeps replacement, so an agent whose window is full gives its thread to a fresh agent. Replacement keeps the team at work for the full 6 hours, but the team passes only 27.8\% of the hidden tests, against 37.0\% with the full harness. Each agent fills its context window quickly, so a context overflow often interrupts its current work and discards its uncommitted changes. Agents are replaced before they push any work. The team pushes to \texttt{main} 101 times, compared to 539 times with the full harness. Replacement thus cannot substitute for context management: for long-horizon tasks, each agent must finish work that needs a consistent context.

\paragraph{Replacement.}
With replacement off, agents that call \texttt{finish()} terminate their threads, so each of the 8 threads holds only its
first agent. The team passes 30.6\% of the tests after 6 hours (\cref{fig:ablation}b), 6.4 points below the full harness
(37.0\%). The two curves stay close for the first 3 hours, and the gap opens later. From 3 to 6 hours the full harness gains
6.1 points and the team without replacement 1.9. The first agent finishes after 2 hours, once all 94 of its own tests pass, and two more
finish at 4 and 5.3 hours. The other five stop in the last 35 minutes, right after the reminder that less than 10\%
of the time is left. In the full harness, a fresh agent takes over each of these threads and continues from the current \texttt{main}.

\paragraph{Coordination.}
The harness keeps the shared repository and turns off the other channels of \cref{sec:coord}.  Agents receive the same task and the same instruction to split the work among themselves; they see a teammate's work only once it is on \texttt{main}. After 6 hours they pass 31.3\% of the tests (\cref{fig:ablation}c), 5.7 points below the full harness (37.0\%) but well above 8 single agents that do not share a repository, whose best run passes 22.5\% (the star in \cref{fig:ablation}c). The shared repository is responsible for most of the gain. Without the coordination channels, the agents can still coordinate on their own inside the repository: we observe that within the first minute, one agent commits a \texttt{PLAN.md} that assigns a component to each agent, and all 8 agents read the plan. However, this emergent communication channel is not stable. The team splits into two competing implementations.
The pass rate dips at about 70 and 100 minutes occur when the deliverable is switched to the other implementation.

\paragraph{Messages.}
With only
direct messages turned off, and the shared board, knowledge records, and notices kept on, 
8 agents pass 36.0\% of the tests
(\cref{fig:ablation}d), only 1.0 point below the full harness, 
indicating that these channels account for most of the 5.7 point gain from coordination. 
Without direct messages, the agents use the environment instead: they run 720 board commands against 443 with messages, and 273 knowledge commands against 175.

\section{Agent Behavior Analysis}
\label{sec:analysis}
One of the key advantages of running \name with open-weight models is that it gives us full visibility: it enables us to not only study the agents' final product, but also the trajectories and reasoning traces of the individual agents. 
We analyze the run logs to pinpoint where a team's gain stems from (\cref{sec:analysis-gain}), analyze conventions teams form for themselves (\cref{sec:analysis-rules}), and examine when adding agents does not help (\cref{sec:analysis-fail}).
\Cref{sec:analysis-tasks} shows how the requirements of different tasks shape the channels a team uses and the tools it introduces.

\subsection{Source of Team Gains}
\label{sec:analysis-gain}
\paragraph{Teams reach tasks that a single agent does not.}
Most of the performance gain coming from scaling up a team lies in the team's ability to reach parts of the task that a single agent does not attempt within its budget. 
On Lean, 8 agents prove 447 more theorems than the single agent; of those, the single agent does not attempt 426. 
This is the same for \texttt{pandoc}, where a third of the tests that 8 agents cover are missed by the single agent's final program.
On BrowseComp-Plus, 8 agents answer
13 questions more questions than the single agent, 8 of which the single agent did not attempt. 
In other words, a team of agents working in parallel covers far more of the task space than a single agent in the same time.
The rest of the gain stems from work the single agent tried and failed: for example, on Lean, there are 21 theorems which the single agent attempted, but failed, and which the team of 8 succeeds in proving (\cref{app:gain-modes}).

\paragraph{Fresh agents open new subtasks.}
Replacing agents keeps improving the team's score late in a run, as each new agent brings a clean context, and thus another attempt at the task. 
When an agent terminates a task, its successor often still finds more work to do. 
The effect is the most pronounced for the single agent: without replacement its run would stop as soon as the first agent quits. 
After the first replacement, the single agent gains 87\% of its final pass rate on \texttt{pandoc} (increasing from 2.8\% to 21.7\%) and more than half of its final speedup on the kernel (improving from 2.84$\times$ to 6.81$\times$). 
On \texttt{pandoc}, the first agent implemented converters for 8 document formats such as HTML and Org. 
It checked them against the reference and quit after 4.3 hours; 
its successors added another 7 document
readers, and a fix
for a parser that hung on hidden inputs, raising the pass rate from 2.8\% to 21.7\%. 
On the kernel speedup task, the first
agent quit at 2.84$\times$ speedup, 
stating that further gains were unachievable; 
3 successors in turn found a modification their
predecessor had ruled out, ending the run at
6.81$\times$ speedup. 

\subsection{Emergent Team Governance}
\label{sec:analysis-rules}

Following \citet{kumar2026scarceemergentinstitutionslonghorizon}, we call a team rule emergent when teams adopt it although no prompt prescribes it, and later agents keep following it. Agents pass such rules on through shared artifacts, such as files on \texttt{main}, and through direct messages. Three behaviors stand out.

\paragraph{Agents introduce a plan board when not provided with one.}
With coordination turned off, one agent writes a \texttt{PLAN.md} document within the first minute that assigns a part of the task to each agent, and all agents read it (\cref{sec:ablation}).  However, this file only partially addresses conflicts, as agents often ignore it and work on achieving the same goals in different implementations.

\paragraph{Teams fall back to one actor given a limited shared resource.}
The system prompt only tells agents to split work in parallel and coordinate with teammates. Yet when parallel actions compete for a limited shared resource, teams switch to a different paradigm, in which one agent acts alone while the others hold back.
On PlanCraft, all agents share one crafting table and a 30-step limit. Instead of acting at the same time, agents pick one teammate to run the crafting actions while the rest only check recipes. Messages asking teammates to let one agent act alone appear in 38\% of episodes with 8 agents, rising to 74\% of episodes with 32 agents. In their reasoning traces, non-acting agents note that holding back saves shared steps, which helps explain why 32-agent teams avoid the large drop seen in fixed multi-agent topologies~\citep{kim2026sciencescalingagentsystems}.

\paragraph{Agents take on specialized roles without being assigned.} To test whether roles come from the DeLM opening, we remove the role of each agent from the opening prompt, so that all 8 agents on \texttt{pandoc} start from the same instructions.
This free-opening team passes 34.9\% of the tests, against 37.0\% with the DeLM opening. Some agents own a module in depth. One agent maintains the Markdown reader for the whole run, and teammates report the parser bugs they find to it instead of editing its file. Others work in breadth, such as one agent that adds about twenty document formats in \texttt{pandoc} one after another.
Roles also change with the phase of the project. One agent builds the software architecture in the first minutes, two agents audit coverage against the reference program midway through the run, and late in the run other agents take over and rework shared code that many output formats depend on. More details are in \cref{app:opening}.

\subsection{Failure Mode Analysis} 
\label{sec:analysis-fail}
Adding agents does not always help. On PlanCraft and \texttt{cppcheck}, teams do no better than a single agent, and on
the GPT-2 kernel the gains saturate at 8 agents. 
These cases fall into two categories: saturation, and lack of knowledge.

\paragraph{Saturation.}
PlanCraft is largely saturated even by a single agent, which already solves 107 of the 117 short tasks, 
leaving little room for improvement for the team. 
Teams in fact perform worse, as they pay a coordination cost without any benefit; teams of 8 and 32 agents solve 104 and 94 tasks.
In PlanCraft, agents act on the
same crafting table and inventory with a shared budget of 30 actions. With 32 agents, the team runs out of this budget in 11 of the episodes, whereas the single agent never exceeds its budget. 
This accounts for most of the tasks where the team loses to the single agent. 

Less extreme saturation appears on the GPT-2 kernel task. 8 agents beat a single agent, reaching a speedup of about 10.4$\times$ in a little over 2 hours, and then mostly wait. More agents find the same speedup faster and then spend more time idle. A team of 32 agents ends at almost the same speedup, 10.11$\times$ against 10.65$\times$ with 8 agents. The team thus saturates at the best speedup these agents can find.

\paragraph{Lack of knowledge.}
Smaller models typically encode less parametric knowledge than their larger counterparts \citep{mallen2023trust}, which can hamper the ability of both single agents and teams of agents. 
On \texttt{cppcheck}, all 3 team sizes score about 6\%. 
We find that this stems from a knowledge mismatch: agents use the reference program incorrectly and thus trigger errors and crashes. 
They take these crashes as intended behavior and copy them into their own program. 
This wrong assumption then spreads between agents in the team: it appears in the reasoning of every agent in the 8-agent team and in 31 in the team of 32 agents in the larger team. Every hidden test starts by running the step whose crash they copied, so their program fails nearly all of them. Adding agents cannot supply knowledge that is not in the parameters or context of any of the agents.

\section{Future Work}
\label{sec:open}
\name makes it possible to run large teams of open-weight agents with full transparency: we can log each agent's reasoning, actions, messages, and even activations. This transparency stands in contrast with multi-agent systems built on proprietary models, which only allow inspecting the actions and messages. This access opens up several key directions for future work. 

\paragraph{Cumulative transmission.}
Many technologies are the result of cumulative processes -- such as cumulative cultural evolution \citep{tennie2009ratcheting} -- whereby innovations are transmitted over generations of agents and accumulate over time. 
\name's sequential scaling hinges on this kind of transmission. 
Teams in \name consist of parallel threads of agents that replace one another, and new generations of agents learn the team's conventions from
what earlier agents left in the shared environment.
This process of transmission introduces a variety of open questions, such as how these conventions accumulate over generations, how they are shaped by optimization pressures, 
and how mistakes propagate across generations.
Reading the agents' reasoning~\citep{korbak2025chain} is one promising source of data for these questions.

\paragraph{Scaling under a budget.}
\name's design raises the question of how to split a fixed budget between different costs:
with a fixed amount of compute, one can run more agents, a larger model, or the same team for longer. 
The answer likely depends on the task.
We find that on longer tasks, adding agents helps when the work divides into units that each agent can check and that compose.
Future work might aim to predict the correct allocation of a budget for a particular task instance, before agents are run.

\paragraph{Multi-agent post-training.}
Another promising direction for future work is to post-train models to operate better inside of \name and to facilitate multi-agent coordination. 
We deliberately keep \name minimal and develop it with Qwen3.8-27B, 
making it easy to use it as a testbed for custom post-trained models.
Post-training for teams has so far been studied on
short reasoning tasks~\citep{subramaniam2025multiagent,park2025maporl}. 
On long tasks, credit assignment becomes more difficult, posing an open challenge that can be studied using our framework. 

\paragraph{Interpretability.} By providing a harness that supports open-weight models, \name makes it possible to study the mechanisms underlying cooperative behavior in agent teams. An open question is how interactions with teammates shape an agent's reasoning and decision-making. For example, changes in the entropy of an agent's output distribution may reveal how communication affects its uncertainty. Probing internal activations could further help us understand how agents represent their teammates' knowledge and intentions, and how these representations influence the way they divide work and coordinate their actions.

\section{Conclusion}
We asked how far a team of small open-weight agents can go on long-horizon tasks, and what makes adding agents help. To study these questions in an open and reproducible way, we propose \name, a harness for decentralized agent teams that works across model sizes and families, including smaller open-weight models.
\name introduces three techniques to address key model limitations: sequential scaling to address early quitting, context management to extend the length of task each agent can handle, and coordination channels and skills to enable agents to communicate their findings and avoid conflicts.
With \name, teams of 8 Qwen3.8-27B agents surpass Claude Opus~5.5 working alone on \texttt{pandoc} and \texttt{rumdl}; we scale the team up to 128 agents on \texttt{pandoc}, where agents pass 53\% of the hidden tests. We find that adding agents pays off most when the work divides into many units that each agent can check and that compose. Sequential scaling keeps the team exploring late in the run. We close by pointing to directions for future work that are opened up by \name. 

\section*{Acknowledgments}
This work was supported in part by funding from Schmidt Sciences and a Cisco Research Award to Elias Stengel-Eskin. 
A portion of this work has taken place in the Learning Agents Research
Group (LARG) at UT Austin.  LARG research is supported in part by NSF (FAIN-2019844, NRT-2125858, OIC-2535195), ONR (N00014-24-1-2550), ARO (W911NF-17-2-0181, W911NF-23-2-0004, W911NF-25-1-0065), Lockheed Martin, Lyda Hill, and Good Systems.  Peter Stone serves as the Chief Scientist of Sony CTC and receives financial compensation for that role. The terms of this arrangement have been reviewed and approved by the University of Texas at Austin in accordance with its policy on objectivity in research.
The authors acknowledge the \href{https://tacc.utexas.edu}{Texas Advanced Computing Center (TACC)} at The University of Texas at Austin for providing computational resources to the research results reported within this paper. 

\section*{AI Use Statement}

We used AI assistants to help with wording and coding. The authors have reviewed all text and code. The ideas, experimental design, experiments and conclusions are the authors' own.

\bibliography{custom}
\bibliographystyle{icml2027}

\newpage
\appendix
\crefalias{section}{appendix}
\crefalias{subsection}{appendix}
\onecolumn

\section{Preliminary Study}
\label{app:prelim}

Before designing \name, we ran a short preliminary study on ProgramBench \texttt{pandoc} to find what limits a small open-weight agent on a long-horizon task.
\paragraph{Setup.} 
We compare a single agent and a team of 8, each with and without context management (trimming and compaction as described in \cref{sec:cm}), and run each setting 3 times with a 30-minute budget. Replacement is off, so each thread holds only its first agent. An agent stops at the first request that no longer fits in its context window, or when it calls \texttt{finish()}. A run ends when the budget ends or all of its agents have stopped. We serve Qwen3.8-27B as in the main experiments. Without context
management, most agents stop before they have a program that builds, and the official grader scores such a program
as 0. We therefore use a lighter version of \texttt{pandoc} in which agents edit a runnable program from the start, so there is no build step. A run's score is the grade of its final \texttt{main}.

\begin{figure}[ht]
    \centering
    \includegraphics[width=\linewidth]{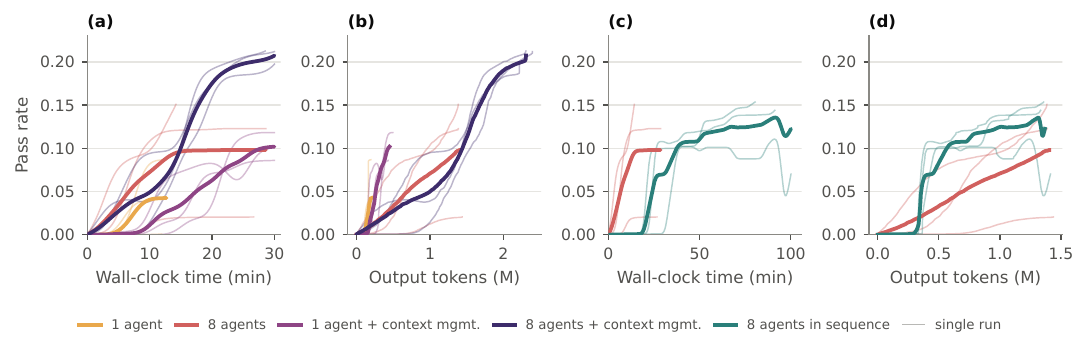}
    \caption{Single runs of the preliminary study (thin lines) and their means (thick lines). (a) Pass rate over
    wall-clock time and (b) over the output tokens of all agents, for 1 and 8 agents with and without context
    management. (c, d) The same for 8 agents without context management, in parallel and in sequence.}
    \label{fig:prelim-runs}
\end{figure}

\paragraph{Without context management, agents stop early.}
Without context management, a single agent fills its context window after about 12 minutes on average and stops with a mean pass rate of 4.2\%. With context management, 
the same single agent keeps working for the whole 30 minutes and reaches 10.2\%, more than twice its pass rate without it.
Each agent of a team of 8 stops the same way once its own window is full, and the last agent of the team stops after about 23 minutes on average. Context management is thus the base on which we build the rest of \name.

\paragraph{More agents hold more context.}
Without context management, a team of 8 produces about 7 times as many output tokens as a single agent (1.4M against 0.2M) and reaches 9.8\%, close to the 10.2\% of a single agent with context management. Crucially, we find that context management and scaling agents are complementary: a team of 8 \emph{with context management} works for the whole 30 minutes and reaches 20.7\%, twice the pass rate of a single agent with context management. Per output token, the single agent passes more tests than the team (\cref{fig:prelim-runs}b), as in the main experiments (\cref{sec:main-results}). Thus, the factor that limits a small agent here is the amount of context it can hold, and both context management and more agents raise it.

\paragraph{Agents in sequence trade wall-clock time for context.}
Replacing an agent whose window is full also gives the team a fresh context. To see how far replacement alone goes, we run 8 agents one after another without trimming or compaction (\cref{fig:prelim-runs}c and d). Once an agent stops, a fresh agent with an empty history takes over its workspace until 8 agents have worked. The 8 agents in sequence produce about as many output tokens as 8 agents in parallel and reach a mean pass rate of 12.3\%, against 9.8\% in parallel. The sequence takes about 90 minutes on average, against about 23 minutes in parallel, so running agents in parallel saves wall-clock time. In these short runs, replacement alone reaches about the pass rate of a single agent with context management. Over 6 hours, however, replacement does not substitute for context management (see \cref{sec:ablation} for details).

\section{Task Details}
\label{app:tasks}
\paragraph{Software rebuild (ProgramBench).}
ProgramBench~\citep{yang2026programbenchlanguagemodelsrebuild} asks agents to
rebuild a program from scratch given only its executable reference program and its
documentation. Agents work in ProgramBench's cleanroom image of each task, which holds the task's documentation and the reference executable but not its source code, and has no network access. The rebuilt program is graded by the fraction of hidden tests
it passes. We use \texttt{pandoc} (a document converter, 5{,}214 tests), \texttt{rumdl} (a
Markdown linter, 3{,}322 tests) and \texttt{cppcheck} (a static analyzer for C and C++, 2{,}126 tests).

\paragraph{GPU kernel (KernelBench).}
From KernelBench~\citep{ouyang2025kernelbench} we take the level-4 task that runs the forward pass of a pretrained GPT-2 in bfloat16. The team must make it as fast as possible. A solution counts only if its outputs match the reference within KernelBench's 1\% tolerance. Agents must write the speedups themselves, so automatic compilers such as \texttt{torch.compile}, CUDA graphs and precision below bfloat16 are not allowed. The score is the speedup over PyTorch eager, which takes 7.5 ms on one GB200 GPU, mostly in Python and launch overhead, so large speedups are possible. All agents of a team share one GPU for testing, and the grader runs on a second GPU.

\paragraph{Formal proof (Lean).}
We take the Testing Lower Bounds (TLB) project \citep{poiroux-etal-2025-rlmeval},
a Lean~4 formalization built on Mathlib \citep{10.1145/3372885.3373824}, 
and strip the proof of every
theorem and lemma, keeping the statements and the project's blueprint. Each of these statements is a target that the team must prove again. Of 1{,}018 targets, 1{,}010 are proved in the original project and form the task. A target counts as proved if its statement is unchanged and its proof type-checks using only the standard axioms. Its proof may use other targets even if they are not yet proved. Each target is therefore scored on its own, so one missing lemma does not cancel every proof that uses it.

\paragraph{Professional knowledge work (diligence).}
In the oil and gas merger task of Harvey's LAB \citep{harveylab2026}, agents review a
443\,MB data room of contracts, filings and financial records, and write a
red-flags report for the acquirer. The report is graded against 438 rubric
criteria, each a pass/fail check that the report states a specific finding.
Each criterion is judged by GPT-5.5 with Harvey's rubric prompt.

\paragraph{Deep research (BrowseComp-Plus).}
BrowseComp-Plus~\citep{chen2025browsecompplus} provides a fixed local corpus for deep research, so that runs
are reproducible. Following the setting of \citet{tao2026traceturnlevelrewardassignment}, agents search and read through a local retriever and
must agree on a single conclusion. We
randomly sample 100 questions from the original 830 set, with 30 minutes of wall-clock time for each. Answers are graded
by the official judge Qwen3-32B.

\paragraph{Planning (PlanCraft).}
PlanCraft~\citep{dagan2025plancraft} asks agents to craft a target item in a Minecraft-style crafting interface,
starting from a given inventory, or to declare the target impossible when it cannot be made. We use the 117 tasks of
its small test split and keep its text observations, its actions and their syntax, its recipe search, and its limit
of 30 actions per task. Each task is one episode with one environment, so all agents of a team act on the same
crafting table and inventory and share the 30 actions; reading the state and searching recipes cost no action. A
task is solved if the target ends up in the inventory, or if it is declared impossible on a task that is. Each task
has 15 minutes of wall-clock time.

\section{Implementation Details}
\label{app:imple}
\label{app:harness}

\subsection{Harness}

\name is built on the GlossoGen codebase~\citep{stengeleskin2026glossogenemergentlanguagecomplex}, and each agent
is a mini-SWE-agent-style loop~\citep{yang2024sweagent} that calls a tool and reads its result.
The deliverable is the \texttt{main} branch of a shared \texttt{git} repository. Each agent works in its own clone
and pushes to \texttt{main}, and a push that would overwrite a teammate's commits is refused. Teammates can also
read each other's unpushed work, which the harness mirrors to a branch per agent after every command.
The board and the knowledge base are one shared log, which agents write through commands and read as files.
Each agent's commands run in a sandbox without network access.
When a teammate starts changing or pushes a file the agent is also working on, the harness adds a short notice to
the agent's next tool result.
The harness is the same for every task. Only the task description, the files and tools an agent can use and the
grader change.

\paragraph{Commands.}
Agents act through the commands in \cref{tab:commands}. Six of them are tool calls, which the model calls
directly. The \texttt{board}, \texttt{know} and \texttt{team} commands are instead small programs in the
agent's sandbox, which the agent runs through \texttt{bash} like any other program. It can therefore combine
them with other commands, for example \texttt{board list | grep parser}.

\begin{table}[t]
  \centering
  \small
  \caption{The commands of \name, grouped by what domain or artifact they act on. }
  \label{tab:commands}
  \begin{tabular}{@{}l l >{\raggedright\arraybackslash}p{8.2cm}@{}}
    \toprule
    Command & Called as & What it does \\
    \midrule
    \multicolumn{3}{@{}l}{\emph{Workspace}} \\
    \texttt{bash(command, intent)} & tool call & Runs one shell command in the agent's own clone; \texttt{intent} says in one line what it is doing. \\
    \midrule
    \multicolumn{3}{@{}l}{\emph{Messages}} \\
    \texttt{send(text, to)} & tool call & Sends a message to the team, to named agents, or to every agent working on a file. \\
    \texttt{wait\_for\_message()} & tool call & Pauses the agent, without model calls, until a message arrives. \\
    \texttt{read\_notifications()} & tool call & Returns the messages and events not yet shown. \\
    \midrule
    \multicolumn{3}{@{}l}{\emph{Board}} \\
    \texttt{board claim KEY PLAN} & shell command & Claims a piece of work and the files it will change; refused if a teammate has already claimed it. \\
    \texttt{board done KEY} & shell command & Closes a claim once the work is on \texttt{main}. \\
    \texttt{board release KEY} & shell command & Gives a claim up. \\
    \texttt{board add KEY WHAT} & shell command & Adds open work for anyone to claim. \\
    \texttt{board list} & shell command & Lists the open claims. \\
    \midrule
    \multicolumn{3}{@{}l}{\emph{Knowledge base}} \\
    \texttt{know fact KEY FACT} & shell command & Records a verified fact with its evidence, such as a command and its output. \\
    \texttt{know fail KEY WHAT} & shell command & Records an approach that was ruled out. \\
    \texttt{know grep}, \texttt{list}, \texttt{show} & shell command & Search and read the records. \\
    \texttt{team inbox} & shell command & Lists teammates' board and knowledge records since the last call. \\
    \midrule
    \multicolumn{3}{@{}l}{\emph{Skills and finishing}} \\
    \texttt{load\_skill(name)} & tool call & Loads the full text of a skill. \\
    \texttt{finish(note)} & tool call & Ends the agent's work; a fresh agent takes its place. \\
    \bottomrule
  \end{tabular}
\end{table}

\paragraph{Base agent.}
The base agent requires an LLM with a chat template, which takes a system prompt followed by alternating turns, and with tool calling, which returns a tool name and its arguments from \cref{tab:commands}. The model keeps no state between calls, so at every step the harness sends the whole conversation again, and \cref{alg:cm} keeps it within a budget $B$ that we set to fit the model's context window. Messages, notices and skills reach the model inside tool results.

Every tool result includes the seconds left. Similar to \citet{zhan2026agenshscalingorganizationalintelligence}, when 60\% of the time is used, the
agent is reminded to finish and push what it has started; when less than 10\%
is left, it is told to stop exploring and make sure its work on the main branch runs. A command output longer than 12{,}000 characters is shortened to its first 8{,}000 and last 4{,}000 characters. A command identical to the agent's previous 2 is not run, and the
agent is told to use the output it already has. Without context management,
coordination and skills, this agent is close to the mini-SWE-agent setup
\citep{yang2024sweagent} that ProgramBench uses for its reference runs.

\paragraph{Context management.}
Before every model request, the harness runs \cref{alg:cm} on the agent's context. It first trims the oldest reasoning, tool output and long tool-call arguments down to a target length, and compacts the history into notes only when trimming cannot bring the context under the threshold.

\begin{algorithm}[h]
  \caption{Context management for one agent, run before every model request. $\hat n(c)$ estimates the tokens of context $c$ from the server's last reported usage. In our runs the threshold is $B = 196{,}608$ tokens, so that the input plus a 32k-token reply fits the 262k-token window, and the target is $L = 2B/3$.}
  \label{alg:cm}
  \renewcommand{\algorithmiccomment}[1]{\hfill{\footnotesize$\triangleright$~#1}}
  \small
  \begin{algorithmic}[1]
    \REQUIRE context $c$, threshold $B$, target $L$
    \IF{$\hat n(c) \le B$ \textbf{and} the server accepted the last request}
      \STATE \textbf{return} $c$
    \ENDIF
    \STATE drop the reasoning of every response except the latest 4 \COMMENT{\textsc{Trim}}
    \FOR{each tool result before the last 12 messages, oldest first, while $\hat n(c) > L$}
      \STATE replace its output with a placeholder, keeping the teammates' messages it delivered
    \ENDFOR
    \FOR{each tool-call argument over 400 characters before the last 12 messages, oldest first, while $\hat n(c) > L$}
      \STATE cut it to its first line, unless it is a message sent to teammates
    \ENDFOR
    \IF[\textsc{Compact}]{$\hat n(c) > B$ \textbf{or} the server rejected the last request as too long}
      \STATE notes $\sim \pi_\theta(\cdot \mid c, \text{compaction request})$ \COMMENT{\cref{lst:compact-request}; no thinking, at most 4{,}096 tokens}
      \STATE $c \gets$ (system prompt, $d$, notes, latest task card and team table, last step)
    \ENDIF
    \STATE \textbf{return} $c$
  \end{algorithmic}
\end{algorithm}

\paragraph{Skills.}
Each skill is a text guide and adds no action to the action set.
At launch, the system prompt (\cref{lst:system-team}) lists every skill by name with a one-line summary and the situation it covers.
When the situation is a command, such as \texttt{board} or \texttt{git push}, the harness holds the command back the first time the agent runs it and returns the skill text instead.
When the situation is an event, such as the first incoming message, the skill comes with the agent's next tool result.
Each agent sees a skill once in this way, and a fresh agent sees it again.
An agent can also read any skill at any time by calling \texttt{load\_skill(name)}.

The compaction prompt and the other prompts and skills the agents receive are listed in \cref{app:prompts}.

\subsection{Evaluation Setting} 
Our figures report performance along three x-axes: wall-clock time, total output tokens, and team size or nominal total parameters. Below we explain what each axis measures and why we choose it.

\paragraph{Wall-clock time.}
Most figures plot the performance scores over wall-clock time. In self-hosted inference, the cost of running is determined by the hardware type and the allocation time, whereas API-based inference is typically priced per token. We therefore give each team size on a given task the same hardware for the same amount of time, controlling the allocated hardware budget (node-hours). 
Larger teams can make better use of the same hardware through concurrent inference: this is an intrinsic benefit of scaling the team size, instead of a factor we seek to erase. Only two larger runs use additional nodes: 5 nodes for running 128 Qwen3.8-27B agents and 2 nodes for running 32 DeepSeek-V4.1-Flash agents.

\begin{figure*}[t]
    \centering
    \includegraphics[width=\linewidth]{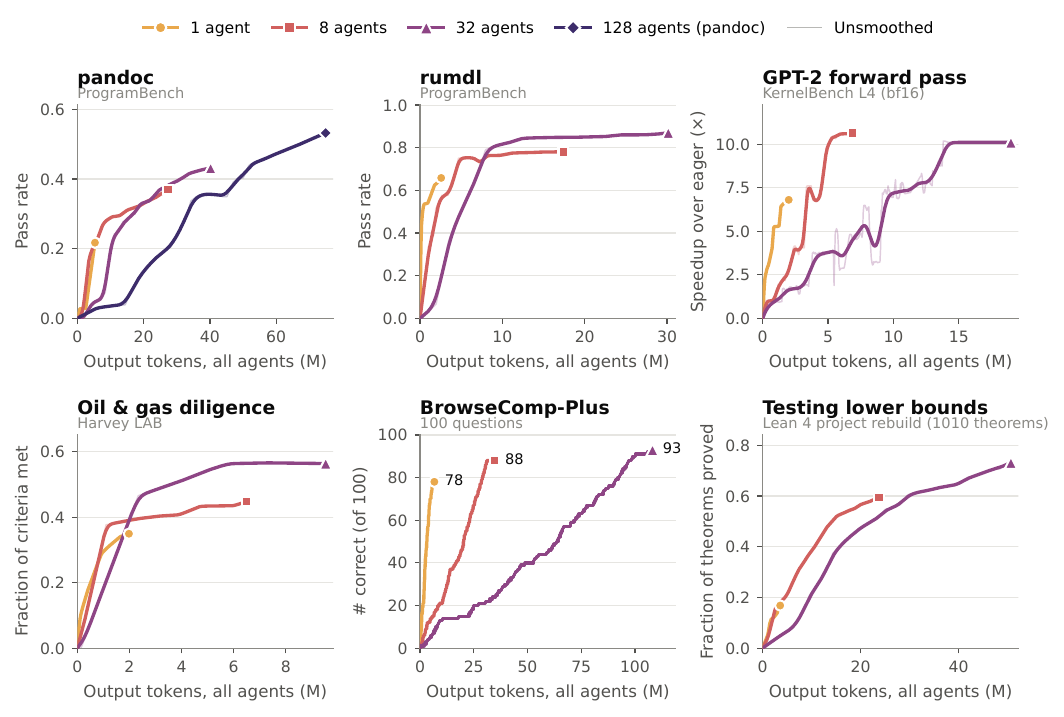}
    \caption{The runs of \cref{fig:main results}, comparing score to the output tokens of all agents. For BrowseComp-Plus, the x-axis counts the output
    tokens of the whole 100-question batch. \name pays for higher performance with more output tokens.}
    \label{fig:scaling-tokens}
\end{figure*}

\paragraph{Output tokens.}
On the same hardware, larger team has higher concurrent requests, allowing it to generate more tokens on the same node in the same time, wall-clock time reflects self-hosted hardware cost whereas token count reflects per-token API pricing.
To show performance under both views, \cref{fig:scaling-tokens} replots the runs of \cref{fig:main results} against the total output tokens generated across all agents. We find that, given the same output tokens, the larger team usually score comparatively or lower than smaller teams. This is consistent with the coordination tax that grows with team size.

\paragraph{Team size and total parameters.} 
We report total parameters in \cref{fig:teaser} to put scaling
model size and scaling team size on a common axis, counting
a team of $N$ agents backed by a model of $P$ parameters as
$N \times P$ parameters. 
Since proprietary models such as GPT-5.6-sol do not disclose
their parameter counts and are served through APIs on hardware
outside our control, their results serve as performance
reference points rather than parameter- or compute-matched
comparisons.

\subsection{Compute}
\label{app:hardware}

\paragraph{Model servers.}
All models are self-hosted. Each episode uses one SGLang~\citep{zheng2024sglang} server (v0.5.23), running on a single node with 4 NVIDIA GB200 GPUs with 185\,GB of memory, tensor parallelism 4. 
Decoding uses multi-token prediction (NEXTN speculative decoding~\citep{3618408.3619203,3692070.3693232} with 3 draft steps and 4 draft tokens), and every server starts from the same random seed. Agents use thinking mode, and we feed their reasoning into their histories. With a 262k-token window and replies of up to 32k tokens, context management starts when the history reaches 196k tokens. 
The 128-agent run uses 5 such nodes.
DeepSeek-V4.1-Flash is served with tensor and expert parallelism 4 on one node and a 1M-token context, with the sampling settings of its model card (temperature 1.0, top-$p$ 0.95, maximal reasoning effort) and replies of up to 65k tokens. The 32-agent run uses 2 such nodes behind the same router. In that run, a reply that contains a
tool call the server could not parse (an empty reply, or tool-call markup left in the text) is dropped and the
request is sent again, at most 3 times; this happened 6 times in 6 hours on \texttt{pandoc}.

We report the serving detail for each task.
Note that on the GPT-2 kernel task, agents are served
on a GB200 node, and each run gets an extra GPU and 36 CPU cores for its agents' kernel optimization work. \Cref{tab:hardware} summarizes the hardware.

\begin{figure}[ht]
    \centering
    \includegraphics[width=\linewidth]{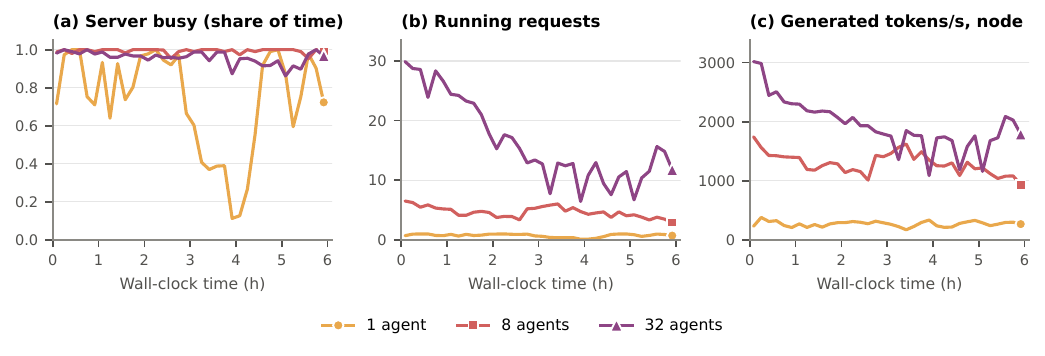}
    \caption{Load on the one 4-GPU server of each \texttt{pandoc} run over 6 hours, for 1, 8 and 32 Qwen3.8-27B agents,
    in 10-minute bins from the server logs. (a) Share of time the server is decoding. (b) Mean number of requests
    running on the server. (c) Tokens generated per second by the server.}
    \label{fig:serving}
\end{figure}

\begin{table}[ht]
  \centering
  \small
  \caption{Hardware of the runs in \cref{tab:main}. Episodes per server are given for 1, 8 and 32 agents. Every node has 4 GB200 GPUs and runs one model server. On the GPT-2
  kernel, each run uses one node to serve and one extra GPU and 36 CPU cores for optimization work.}
  \label{tab:hardware}
  \begin{tabular}{@{}l l l l@{}}
    \toprule
    Task & Hardware & Episodes per server & Budget \\
    \midrule
    \texttt{pandoc}, \texttt{rumdl}, \texttt{cppcheck} & 1 node, 4 GPUs & 1 / 1 / 1 & 6 h \\
    Lean & 1 node, 4 GPUs & 1 / 1 / 1 & 6 h \\
    Diligence & 1 node, 4 GPUs & 1 / 1 / 1 & 2 h \\
    BrowseComp-Plus & 1 node, 4 GPUs & 32 / 4 / 1 & 30 min / question \\
    PlanCraft & 1 node, 4 GPUs & 32 / 4 / 1 & 15 min / task \\
    GPT-2 kernel & 2 nodes, 5 GPUs   & 1 / 1 / 1 & 6 h \\
    \midrule
    \texttt{pandoc}, 128 agents & 5 nodes, 20 GPUs & 1 & 6 h \\
    \texttt{pandoc}, 32 DeepSeek agents & 2 nodes, 8 GPUs & 1 & 6 h \\
    \bottomrule
  \end{tabular}
\end{table}
\newpage
\paragraph{Server load.}
We measure server load in two ways on the three \texttt{pandoc} runs with 1, 8 and 32 agents (\cref{fig:serving}). The first is busy time, which is the share of time at least one request is running on the server.
This metric shows how much of the time the server is not idle. 
A single agent leaves the server idle 26\% of the time while its commands run, whereas teams of 8 and 32 agents keep it busy over 95\% of the time.

We also measure the number of running requests and generation throughput, which characterize serving parallelism.
A single agent has at most one request on the server, so the server decodes a batch of one. Only 16 of the 32 agents have a request on the server at a time on average, while the others run commands or wait, and this number falls from about 30 in the first hour to about 10 after 3 hours as agents spend more time waiting (\cref{app:gain-modes}). More requests in flight form larger decode batches, so the same node generates more tokens per second: about 280, 1{,}300 and 1{,}900 for 1, 8 and 32 agents.

\subsection{Baseline harnesses}
\label{app:baselines}
Every baseline uses the same model serving recipe as our experiments.
No baseline gets our context management or skills.
\begin{itemize}
\item \textbf{Claude Opus~5.5 single agent}~\citep{anthropic2026claudeopus55}.
We run Claude Code (v2.1.339) with Claude Opus~5.5 as a single agent in our sandbox, with its subagent tools disabled and the same wall-clock budget as our teams. On ProgramBench it gets ProgramBench's own system and task prompts, and on the other tasks the same task description as our agents. Opus works for the whole time budget. When it ends its session early, we resume the session and tell it how much time is left. The only exception is Lean, where it stops 36 minutes early after proving every target. On BrowseComp-Plus it answers 8 questions at a time.
    \item \textbf{Agensh}~\citep{zhan2026agenshscalingorganizationalintelligence}. Its team driver runs unchanged
    (waking, reminders, idle watchdog, board and chat); only the container layer is replaced by processes on the
    node. Each worker is the Copilot CLI (v1.0.70) with Agensh's settings, and it reaches Qwen3.8-27B through Copilot's
    own provider for chat-completions models and our proxy. We give Copilot a prompt budget of 180k tokens, so it
    compacts its history at 144k by its own count, which leaves room for the difference from Qwen's token count and
    for a 32k reply within the 262k window. None of the workers overflows the window.
    An earlier run, in which Copilot used the Responses API as Agensh does with GPT models, passed 23.0\%. Copilot could
    not count the reasoning that the proxy returned through that API, so 4 of the 8 workers overflowed the window and
    stalled for 1.7 to 5 hours.
    \item \textbf{DeLM}~\citep{mao2026decentralizedmultiagentsystemsshared}. We keep its board, worker harness (Claude
    Code driven by DeLM's own driver, with its flags, tool restrictions and time limit) and records are unchanged.
    Each worker runs in the cleanroom image with its own copy of the workspace and a network namespace that reaches
    only the board and the proxy. DeLM lets every worker submit to its own verifier, but ProgramBench grades one
    submission per run, so we add an integrator: in the last 15 minutes of the budget, the same agent program
    reads every worker's final workspace and assembles the single submission that is graded.
    
    \item \textbf{Claude Code agent teams}~\citep{anthropic2026agentteams}. Claude Code (v2.1.332) starts
teammates only in interactive mode, so we run its lead agent in a terminal driven by a script. All teammates
share one workspace and use Qwen3.8-27B through our proxy, with its 262k context window. We add a prompt paragraph that asks the lead agent to start 7 teammates and coordinate
them with messages, a reminder of the time left when the team has been idle for 5 minutes, and automatic answers to the confirmation questions Claude Code asks before destructive commands.
    
    \item \textbf{mini-SWE-agent}~\citep{yang2026programbenchlanguagemodelsrebuild}. A single agent with its
    default loop and no context management.
\end{itemize}

\newpage
\section{Additional Experiments and Agent Behavior Analysis}
\label{app:gain-modes}
\begin{figure}[t]
    \centering
    \begin{subfigure}[b]{0.315\linewidth}
        \centering
        \includegraphics[width=\linewidth]{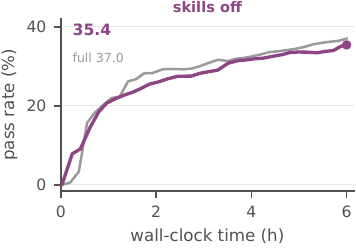}
        \caption{}
        \label{fig:skill-ablation}
    \end{subfigure}\hfill
    \begin{subfigure}[b]{0.315\linewidth}
        \centering
        \includegraphics[width=\linewidth]{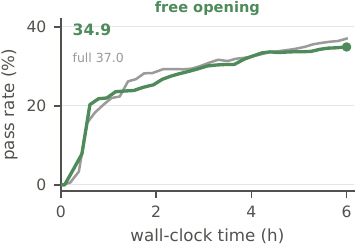}
        \caption{}
        \label{fig:opening-ablation}
    \end{subfigure}\hfill
    \begin{subfigure}[b]{0.33\linewidth}
        \centering
        \includegraphics[width=\linewidth]{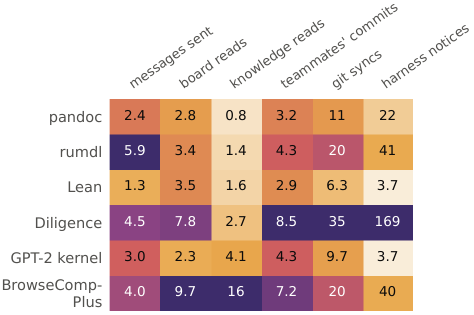}
        \caption{}
        \label{fig:channels}
    \end{subfigure}
    \caption{Agent behavior. (a) Skills off and (b) a free opening with 8 agents on \texttt{pandoc}: pass rate on the hidden tests over
    6 hours, against the full harness (gray). (c) Channel use per agent-hour by teams of 32 Qwen3.8-27B agents. Each
    column is shaded relative to its own maximum. Teammates' commits are commands that inspect \texttt{main} or a
    teammate's unpushed work; harness notices are lines the harness adds to an agent's tool results when a teammate
    pushes or starts changing the agent's files.
    }
    \label{fig:behavior}
\end{figure}

We extend the analysis in \cref{sec:analysis} by examining how the harness, task, and base model shape team behavior. \Cref{fig:behavior} shows how teams adapt to different coordination settings.

\subsection{Variance across Random Seeds}
\label{app:seeds}
We run 8 agents on \texttt{pandoc} with three sampling seeds (0, 2 and 4) and keep the rest of \name unchanged. The teams pass 37.0\%, 38.8\% and 36.1\% of the tests after 6 hours, a mean of 37.3\% with a standard deviation of 1.4 points. Given the small variation in this setting, we use a single sampling seed (0) for the remaining experiments.
Despite similar pass rates, the teams differ in how often they exchange messages and claim tasks on the board. Over 6 hours, the teams with seeds 0, 2, and 4 send 218, 170, and 167 messages and make 78, 81, and 41 task claims, respectively. The team with seed~4 makes roughly half as many claims as the team with seed~0, yet its final pass rate is only 0.9 percentage points lower.

\subsection{Skills influence agent behaviors}
\label{app:skill-ablation}
\Cref{fig:skill-ablation} removes all skill guides from 8 agents on \texttt{pandoc}, keeping the rest of \name unchanged. 
The agent team still works well, passing 35.4\% of the tests after 6 hours, against 37.0\% with skills, and shows a similar curve to the full harness. 
This is expected because our harness itself keeps the shared repository consistent.
For example, only fast-forward pushes are accepted, and agents are told when a teammate pushes to or starts changing a file they are working on. 
Skills largely affect \emph{how} agents work.
Without skills, agents push less often (382 compared with 539 accepted pushes) and make larger commits (a median of 74 against 42 changed lines).
They also record fewer facts in the knowledge base (12 against 22 per hour). 
Larger and less frequent pushes leave each agent's progress out of \texttt{main} for longer, meaning its teammates build on an older version of the program and each team member's work drifts further apart. 
With skills, the team takes smaller, verified
steps that teammates can immediately build on.

\subsection{Homogeneous agents develop their own roles in the team}
\label{app:opening}
\name starts a team with the four-role opening of DeLM (\cref{sec:coord}), in which the first agent splits the task on the board and each other agent starts in a different direction (\cref{lst:directions}). To see what these roles contribute, we also run 8 agents with a free opening, where every agent gets the same system prompt and no role.
After 6 hours, the free-opening team passes 34.9\% of the tests, against 37.0\% with the DeLM opening, and its curve stays close to that of the full harness throughout (\cref{fig:opening-ablation}). Without assigned roles, the agents first collide on how to organize the project. Within the first minute, three agents propose three different layouts for the same core files, and after a short exchange of messages one agent posts a final split that the rest of the team follows.

Over the run, the team specializes in two ways.
Agents differ first in the scope of what they own: some maintain one module in depth, while others cover many formats in breadth. Agent\_8 keeps the Markdown reader for the whole run, teammates send it the parser bugs they find instead of editing its file, and the fresh agent that replaces it keeps the same file. Another sweeps breadth, like agent\_5, claiming and pushing about twenty output formats one after another.
Roles also change with the phase of the project. Early on, the agent that posted the split builds the shared skeleton and tells teammates which interfaces their readers and writers must follow. In the middle of the run, two agents audit coverage against the reference program, listing the output and input formats that are still missing and splitting them into batches that teammates claim within minutes. Late in the run, two agents pull code that several formats share out of their writers into common modules.

\subsection{The tasks shape the use of the harness}
\label{sec:analysis-tasks}

Agent teams are exposed to the same coordination channels, but each task has different preference. As we show in \cref{fig:channels}, Lean teams barely
talk: 32 agents only send 1.3 messages per agent-hour, since Lean's proof checker tells each agent whether its own proof holds. Code teams coordinate through the repository: team of 32 synchronize
with \texttt{main} 11 times per agent-hour. The diligence team writes a single report and receives the most overlap notices, 169 notices per agent-hour. The kernel team uses the knowledge base to share measurements, and BrowseComp-Plus agents use it to share evidence.

\subsection{The base model shapes how teams coordinate}
\label{sec:analysis-model}
\label{app:model-compare}
On \texttt{pandoc}, DeepSeek-V4.1-Flash teams coordinate more by talking to each other, and Qwen3.8-27B teams more
through shared records. With 32 agents, DeepSeek agents send 954 messages over 6 hours against 544 for Qwen, address
93\% of them to named teammates against 83\%, and look at teammates' unpushed work 146 times against 77. Qwen agents
instead write twice as many knowledge records (519 against 238). Both models get the same channels and skills, so the
style comes from the model. \citet{kumar2026scarceemergentinstitutionslonghorizon} report a similar split in
agents bargaining for a shared resource: newer frontier models form relational arrangements, while smaller models
fall back on simple rules.
\section{Prompts and Skills}
\label{app:prompts}
This section lists the prompts and skills of \name as the agents received them, copied from the traces of the runs
in \cref{tab:main}. Where a text depends on the task or the agent, we show it for \texttt{pandoc} and for agent\_1 of
the 8-agent team. All tasks of one kind (coding, proof, document, research or planning) get the same texts, which
differ only in a few values such as the path of the reference program. No prompt or skill names a task or contains
its tests or answers.

\subsection{System prompt and first message}
\Cref{lst:system-team} is the system prompt of a team member and \cref{lst:system-solo} that of the single agent.
The team prompt gives the agent's ID and teammates, the team's opening, the instruction for the task's kind, the
shell tool and the team records, and an index of the skills; the protocol of the harness's own tools follows. The
opening follows DeLM~\citep{mao2026decentralizedmultiagentsystemsshared}: agent\_1 creates the first work items, and
the other agents start in one of 3 directions in turn (\cref{lst:directions}). The document task has its own
4 directions, written for reviewing documents into one report. On Lean, the instruction for the task's kind
reads ``Lean checks every proof: compile what you change (lake env lean FILE, or lake build) before you push it, and
keep every file compiling'', and commands time out after 600\,s. The diligence prompt adds that bash drops dollar
amounts inside double quotes, so agents should quote records with single quotes. The first user message is ``Call
read\_notifications() once to receive your task card. Then work with your task's tools and send.'' The task card is
the task's \texttt{TASK.md} (\cref{app:tasks}), and every agent gets the same card, a replacement too.

\promptfilebreakable{System prompt, agent\_1 of 8}{system}{prompts/system_team.txt}
\captionof{promptfloat}{System prompt of agent\_1 in the 8-agent team on \texttt{pandoc}.}
\label{lst:system-team}
\medskip
\begin{promptfloat}[h]
  \promptfile{System prompt, single agent}{system}{prompts/system_solo.txt}
  \caption{System prompt of the single agent on \texttt{pandoc}.}
  \label{lst:system-solo}
\end{promptfloat}
\begin{promptfloat}[h]
  \promptfile{Starting directions, agents 2 to 8}{system}{prompts/directions.txt}
  \caption{Starting directions of the other agents of a coding team; agent\_1's is in \cref{lst:system-team}.}
  \label{lst:directions}
\end{promptfloat}

\subsection{Context management}
Trimming (\cref{alg:cm}) changes the history without a prompt. When trimming no longer keeps the history under the threshold, the
agent receives the request in \cref{lst:compact-request}. Its reply replaces the old history in the frame of
\cref{lst:compact-notes}, followed by the agent's last step. A replacement agent gets no prompt of its own: it starts
from the system prompt, the first message and the task card, in a fresh clone of \texttt{origin/main}.

\begin{promptfloat}[h]
  \promptfile{Compaction request}{user}{prompts/compact_request.txt}
  \caption{Compaction request (4,096 is the token limit of the reply).}
  \label{lst:compact-request}
\end{promptfloat}
\begin{promptfloat}[h]
  \promptfile{Notes that replace the old history}{user}{prompts/compact_notes.txt}
  \caption{The notes as they replace the old history; angle brackets mark the filled-in parts.}
  \label{lst:compact-notes}
\end{promptfloat}

\subsection{Skills}
\Cref{tab:skills} lists every skill, when the environment shows it and which tasks get it. The texts below are rendered for
\texttt{pandoc} with 8 agents, except the proof, document and research skills, which are rendered for Lean, diligence and BrowseComp-Plus. The single agent gets the same texts without the lines about teammates. The intent skill has no trigger, so an agent sees it only if it loads it; one agent did so in all Qwen3.8-27B runs of
\cref{tab:main}.

\begin{table}[h]
\centering
\small
\caption{Skills of \name. Team skills above the line, task skills below. Tasks: C coding (ProgramBench and the GPT-2
kernel, which has no reference program and so no reference\_probing), P proof (Lean), D document (diligence),
R research (BrowseComp-Plus); PlanCraft gets the 6 team skills of the first rows only. Words: as rendered in the prompts below.
}
\label{tab:skills}
\begin{tabular}{@{}l >{\raggedright\arraybackslash}p{8.4cm} l c r@{}}
\toprule
Skill & Exposed when & Tasks & Team only & Words \\
\midrule
routing & Before your first message, board entry or knowledge record. & all & \checkmark & 163 \\
messaging & Sending a message or waiting for one, or when a part a teammate claimed or promised is still missing when you need it. & all & \checkmark & 150 \\
board & Choosing what to work on, or using the board command. & all & \checkmark & 249 \\
knowledge & Learning or ruling out a rule, or using the know command. & all & & 175 \\
git\_workspace & Before committing or pushing, or when a push is rejected. & all & & 263 \\
peer\_awareness & Teammates' records or messages arrive. & all & \checkmark & 141 \\
intent & Starting a new piece of work, or when reminded to give an intent. & C, P, D, R & \checkmark & 118 \\
\midrule
reference\_probing & Before running the reference program. & C & & 123 \\
implementation\_loop & Before writing the program, or when time passes with nothing working. & C & & 79 \\
proof\_loop & Before writing proofs, or when time passes with nothing proved. & P & & 156 \\
diversity\_exploration & Before your first search, or after searches stop producing progress. & R & & 180 \\
factuality & Recording a fact, adopting a claim, or writing an explanation. & R & & 144 \\
answer\_verification & Before writing or pushing \texttt{ANSWER.md}. & R & & 104 \\
submission\_check & Little time left, or before submitting. & C, P, D, R & & 55--86 \\
\bottomrule
\end{tabular}
\end{table}

\begin{promptfloat}[h]
  \promptfile[SkillAccent]{Skill: routing}{tool result}{prompts/skill_routing.txt}
  \caption{Skill routing.}
  \label{lst:skill-routing}
\end{promptfloat}
\begin{promptfloat}[h]
  \promptfile[SkillAccent]{Skill: messaging}{tool result}{prompts/skill_messaging.txt}
  \caption{Skill messaging.}
  \label{lst:skill-messaging}
\end{promptfloat}
\begin{promptfloat}[h]
  \promptfile[SkillAccent]{Skill: board}{tool result}{prompts/skill_board.txt}
  \caption{Skill board.}
  \label{lst:skill-board}
\end{promptfloat}
\begin{promptfloat}[h]
  \promptfile[SkillAccent]{Skill: knowledge}{tool result}{prompts/skill_knowledge.txt}
  \caption{Skill knowledge.}
  \label{lst:skill-knowledge}
\end{promptfloat}
\begin{promptfloat}[h]
  \promptfile[SkillAccent]{Skill: git\_workspace}{tool result}{prompts/skill_git_workspace.txt}
  \caption{Skill git\_workspace.}
  \label{lst:skill-git_workspace}
\end{promptfloat}
\begin{promptfloat}[h]
  \promptfile[SkillAccent]{Skill: peer\_awareness}{tool result}{prompts/skill_peer_awareness.txt}
  \caption{Skill peer\_awareness.}
  \label{lst:skill-peer_awareness}
\end{promptfloat}
\begin{promptfloat}[h]
  \promptfile[SkillAccent]{Skill: intent}{tool result}{prompts/skill_intent.txt}
  \caption{Skill intent.}
  \label{lst:skill-intent}
\end{promptfloat}
\begin{promptfloat}[h]
  \promptfile[SkillAccent]{Skill: reference\_probing (coding)}{tool result}{prompts/skill_reference_probing.txt}
  \caption{Skill reference\_probing (coding).}
  \label{lst:skill-reference_probing}
\end{promptfloat}
\begin{promptfloat}[h]
  \promptfile[SkillAccent]{Skill: implementation\_loop (coding)}{tool result}{prompts/skill_implementation_loop.txt}
  \caption{Skill implementation\_loop (coding).}
  \label{lst:skill-implementation_loop}
\end{promptfloat}
\begin{promptfloat}[h]
  \promptfile[SkillAccent]{Skill: submission\_check (coding)}{tool result}{prompts/skill_submission_check_coding.txt}
  \caption{Skill submission\_check (coding).}
  \label{lst:skill-submission_check_coding}
\end{promptfloat}
\begin{promptfloat}[h]
  \promptfile[SkillAccent]{Skill: proof\_loop (Lean)}{tool result}{prompts/skill_proof_loop.txt}
  \caption{Skill proof\_loop (Lean).}
  \label{lst:skill-proof_loop}
\end{promptfloat}
\begin{promptfloat}[h]
  \promptfile[SkillAccent]{Skill: submission\_check (Lean)}{tool result}{prompts/skill_submission_check_proof.txt}
  \caption{Skill submission\_check (Lean).}
  \label{lst:skill-submission_check_proof}
\end{promptfloat}
\begin{promptfloat}[h]
  \promptfile[SkillAccent]{Skill: submission\_check (diligence)}{tool result}{prompts/skill_submission_check_document.txt}
  \caption{Skill submission\_check (diligence).}
  \label{lst:skill-submission_check_document}
\end{promptfloat}
\begin{promptfloat}[h]
  \promptfile[SkillAccent]{Skill: diversity\_exploration (BrowseComp-Plus)}{tool result}{prompts/skill_diversity_exploration.txt}
  \caption{Skill diversity\_exploration (BrowseComp-Plus).}
  \label{lst:skill-diversity_exploration}
\end{promptfloat}
\begin{promptfloat}[h]
  \promptfile[SkillAccent]{Skill: factuality (BrowseComp-Plus)}{tool result}{prompts/skill_factuality.txt}
  \caption{Skill factuality (BrowseComp-Plus).}
  \label{lst:skill-factuality}
\end{promptfloat}
\begin{promptfloat}[h]
  \promptfile[SkillAccent]{Skill: answer\_verification (BrowseComp-Plus)}{tool result}{prompts/skill_answer_verification.txt}
  \caption{Skill answer\_verification (BrowseComp-Plus).}
  \label{lst:skill-answer_verification}
\end{promptfloat}
\end{document}